\documentclass[11pt,a4paper]{article}

\usepackage[margin=1in]{geometry}
\usepackage{setspace}
\usepackage[T1]{fontenc}
\usepackage{lmodern}
\usepackage{microtype}
\usepackage{graphicx}
\usepackage{xcolor}
\usepackage{amsmath,amssymb}
\usepackage[
    font={small,singlespacing},
    labelfont=bf,
    labelsep=period
]{caption}
\usepackage[numbers,sort&compress]{natbib}
\usepackage[hidelinks]{hyperref}
\usepackage{doi}
\usepackage{placeins}
\usepackage[mathlines]{lineno}

\title{What a recurrent neural population must preserve to remember}
\author{Daison Darlan$^{1}$, Adeyinka Adedigba$^{1}$, Rammohan Mallipeddi$^{1,*}$\\[5pt]
\small $^{1}$School of Artificial Intelligence, Kyungpook National University, Daegu, Republic of Korea\\
\small $^{*}$Correspondence: \href{mailto:mallipeddi.ram@gmail.com}{mallipeddi.ram@gmail.com}}
\date{}
\begin{document}
\maketitle

\begin{abstract}

Understanding how biological and artificial networks use information requires knowing which changes in neural activity affect behaviour. During working memory, activity can change while the remembered item remains the same. What must that activity preserve for recall? We combined observations of recurrent neural networks with targeted perturbations. Before training, networks reported the cue at chance. Yet decoders identified the cue, and trial-specific fluctuations predicted subsequent activity. After training, recombining state components across trials with the same cue preserved recall. Displacements toward another cue impaired recall more than equally large random displacements. For continuous memory, displacements along the direction encoding the remembered angle shifted reports more than orthogonal displacements of equal length. Leaky and gated networks showed nearly identical sensitivity despite a tenfold difference in estimated transverse relaxation time. These findings suggest comparing responses to matched perturbations to identify which distinctions different networks preserve for recall.

\end{abstract}

\section*{Introduction}

Working memory allows past events to guide behaviour after the sensory input has disappeared. During a delay, individual neurons can change their responses and the population can pass through a succession of activity patterns. Even the neurons that encode a task can change from one day to the next while behaviour remains stable \cite{stokes2013,murray2017,driscoll2017,rule2019}. Recall may therefore tolerate some changes in population activity while remaining sensitive to others. Identifying these changes is important both for explaining how neural populations maintain information and for understanding how artificial networks use their internal representations.

Attractor models explain memory through the convergence of population activity toward particular states \cite{compte2000,wang2001,wimmer2014,inagaki2019}. Dynamic-coding accounts show how information can remain available while activity evolves within a subspace or along a trajectory \cite{stokes2013,murray2017,stroud2023}. Can networks with different dynamics tolerate the same kinds of changes in population activity?

Decoders reveal what information an external observer can recover. Pairwise statistical models quantify dependencies between units at a given time \cite{schneidman2006}, whereas kinetic models assess how the activity of units at one time predicts their subsequent activity \cite{roudi2011}. Inferred couplings need not reflect the underlying recurrent connectivity \cite{dasfiete2020}, and information accessible to a decoder need not guide behaviour \cite{langdon2025}.

Perturbation experiments address the functional role of activity more directly. In mouse premotor cortex, for example, delay activity can recover after an optogenetic perturbation or switch to another endpoint associated with a different action \cite{li2016,inagaki2019}. Stimulating a few neurons can also bias a later choice \cite{daie2021}. However, incomplete access to the full neural state makes it difficult to specify precisely which changes were tolerated.

A related problem arises in machine learning. Probes can recover information from trained networks without establishing whether the network actually uses that information \cite{hewitt2019,ravichander2021,belinkov2022}. Interventions that remove information or replace internal states with those produced by other inputs can test whether the information plays a functional role \cite{elazar2021,geiger2021}. Causal abstraction provides a framework for testing whether different internal states correspond to the same high-level variable. One approach is to replace states hypothesized to be equivalent and examine whether the predicted behaviour is preserved \cite{chan2022,geiger2025}.

Recurrent neural networks trained on memory tasks provide a controlled setting for such tests \cite{barak2017,richards2019,yangwang2020,doerig2023,masse2019}. Their dynamics can be examined directly \cite{sussillo2013,mante2013,yang2019,driscoll2024}. We can observe and replace every component of the network state while holding subsequent inputs and noise fixed. This allows us to compare observations and interventions in a system with known dynamics \cite{jonas2017,lindsay2023}. The recurrent architecture can also influence the solution a network learns \cite{tolmachev2025}. Comparisons across architectures can therefore help distinguish the functional properties of a representation from the dynamics that implement them.

Here we investigate which changes in recurrent population activity preserve recall and whether different dynamics can support similar tolerance to those changes. For discrete memory, we fix the intervention time, subsequent inputs and recurrent noise. We call two population states equivalent if they produce the same report under these conditions. Such states belong to the same recall-equivalent class, and the reported item identity provides a task-level coordinate that distinguishes these classes. For continuous memory, we instead examine how much the reported value changes under a perturbation. Neither definition requires equivalent states to form an attractor basin or the memory coordinate to correspond to a fixed linear direction. Equivalence under one task continuation also need not imply equivalence under a different continuation.

We first compared decodability, noise correlations and functional coupling before and after training. As expected from work on random recurrent networks \cite{jaeger2001,maass2002}, cue information was available before training, but learning improved its accessibility across time and delay lengths. Noise correlations declined with training, and functional coupling was detectable even before training. We then used state replacement and matched-distance perturbations to distinguish changes that preserve recall from those that alter the remembered content. Finally, we compared the dynamics supporting recall in discrete and continuous tasks and in leaky and gated recurrent networks. Across these tasks, the effect of a displacement depended on its direction relative to the representation of the remembered item. Networks with different dynamics showed similar patterns of sensitivity. In some cases, recall remained accurate even when activity had only partially recovered.

\section*{Results}

\subsection*{Training improves the generalization of cue decoding across the delay}

\begin{figure}[p]
\centering
\includegraphics[width=\textwidth,height=0.94\textheight,keepaspectratio]{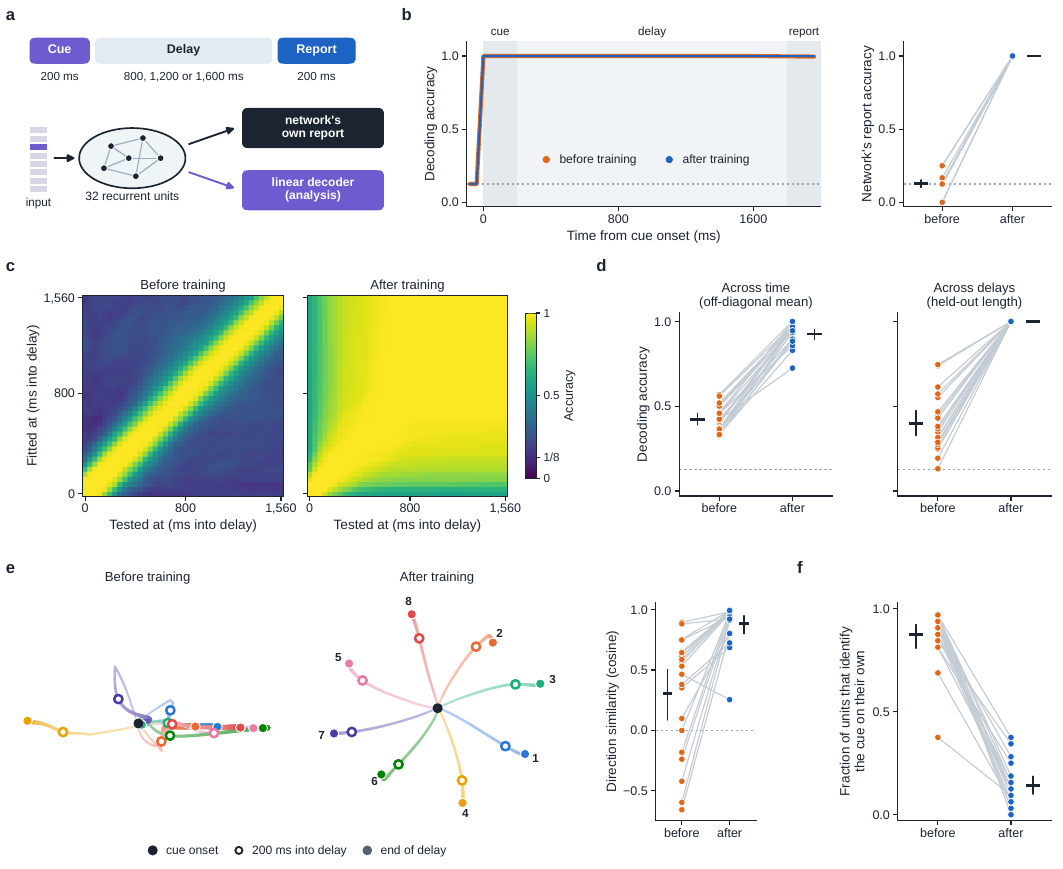}
\caption[Training improves the generalization of cue decoding across the delay.]{\textbf{Training improves the generalization of cue decoding across the delay.} \textbf{a,} Delayed-report task. One of eight cues is shown for 200~ms, followed by a delay of 800, 1,200 or 1,600~ms and a 200-ms report. The network answers through its own output units; the linear decoder is an analysis tool fitted to unit activity.
\textbf{b,} Left, accuracy of decoders fitted and tested at each moment of the 1,600-ms delay, before (orange) and after (blue) training; lines are means and shading interquartile ranges over networks (the two lines overlap near 1). Right, accuracy of the network's own report.
\textbf{c,} Cross-temporal decoding, averaged over networks: accuracy of a decoder fitted at one moment of the delay (row) and tested at another (column).
\textbf{d,} Left, mean off-diagonal accuracy of the matrices in \textbf{c}. Right, accuracy at the end of a held-out delay length of a decoder fitted at the end of the other two, averaged over the three held-out lengths. One-sided sign tests, Holm-adjusted $P=1.9\times10^{-6}$ for each.
\textbf{e,} Cue-averaged trajectories of network~8 on its first two principal components, from cue onset (black dot) to the end of the delay (filled circles); open circles mark 200~ms into the delay, lines thicken with time and numbers identify cues. Right, direction similarity: cosine similarity between the cue's state relative to the mean over cues at 200~ms into the delay and at its end, averaged over cues; 1 indicates no change in direction (descriptive).
\textbf{f,} Fraction of units whose activity alone identifies the cue at mid-delay (held-out accuracy at least 0.75).
In \textbf{b} (right), \textbf{d}, \textbf{e} (right) and \textbf{f}, points are networks, grey lines join the same network, black bars are means with 95\% bootstrap intervals and dashed lines mark chance (0.125). $n=20$ networks. Every network is shown in Extended Data Figs~\ref{ed:tg} and~\ref{ed:space}; the distractor task in Extended Data Fig.~\ref{ed:dms}.}
\label{fig:representation}
\end{figure}

A network may fail to report a cue because information about it is no longer accessible from population activity, or because the network does not use the information that remains. To distinguish these possibilities, we trained 20 independent recurrent networks, each with 32 rate units whose activity varied continuously. On each trial, the network received one of eight cues. After a delay of 800, 1,200 or 1,600~ms, it had to report which cue it had received (Fig.~\ref{fig:representation}a). We then compared task performance and population activity in each network before and after training.

We specified each statistical test before analysing the networks to which it applied. The original tests were developed on five separate discovery networks. For the four experiments added later, the tests were specified in dated protocols before any of their outcomes were examined (Methods). Analyses without a test are marked as descriptive in the figure legends.

Untrained networks reported the cue at chance (accuracy 0.13 at the 1,600-ms delay; chance 0.125). However, separate linear decoders fitted at each moment identified the cue throughout the delay (mean accuracy above 0.999; Fig.~\ref{fig:representation}b). This is consistent with the ability of random recurrent networks to retain a decodable trace of their recent inputs \cite{jaeger2001,maass2002}. Even a single decoder fitted jointly using activity at the end of all three delay lengths could recover the cue almost as well (0.98). Could a decoder fitted at one time also identify the cue at other times?

Training improved generalization across time (mean off-diagonal accuracy rose from 0.42 to 0.93; Fig.~\ref{fig:representation}c,d). When we fitted a decoder to activity at the end of two delays and tested it at the end of the third, accuracy rose from 0.40 to 0.999 (Fig.~\ref{fig:representation}d). Both increases held in all 20 networks (mean differences 0.50 and 0.60; one-sided sign tests, Holm-adjusted $P=1.9\times10^{-6}$ for each; Extended Data Fig.~\ref{ed:tg}). Thus, training made cue information more consistently accessible to a fixed linear decoder across times and delay lengths.

Population trajectories illustrate the accompanying change in representational geometry (Fig.~\ref{fig:representation}e; every network in Extended Data Fig.~\ref{ed:space}). Before training, cue trajectories curved and crossed in the projection, and their cue-relative directions changed during the delay. After training, the trajectories resembled spokes radiating from a common origin. After training, each cue's direction relative to the mean population state across cues was more similar at 200~ms into the delay and at its end (mean cosine similarity 0.89 after training and 0.30 before).

Training also reduced the extent to which individual units alone carried decodable cue information. At mid-delay, 87\% of units could individually identify the cue before training (held-out accuracy at least 0.75), compared with 14\% after training (lower in 20 of 20 networks; Fig.~\ref{fig:representation}f). Mean single-unit decoding accuracy also fell from 0.85 to 0.58. Improved generalization across delay lengths was also observed when a sample had to be held through an irrelevant distractor. In nine networks trained on a delayed match-to-sample task with an irrelevant distractor, a decoder fitted at the end of two delay lengths identified the remembered sample at the end of the third with accuracy 0.17 before training and 0.88 after training (9 of 9 networks; $P=0.002$; Extended Data Fig.~\ref{ed:dms}).

\subsection*{Noise correlations weaken as recall becomes reliable}

\begin{figure}[!t]
\centering
\includegraphics[width=\textwidth,height=0.94\textheight,keepaspectratio]{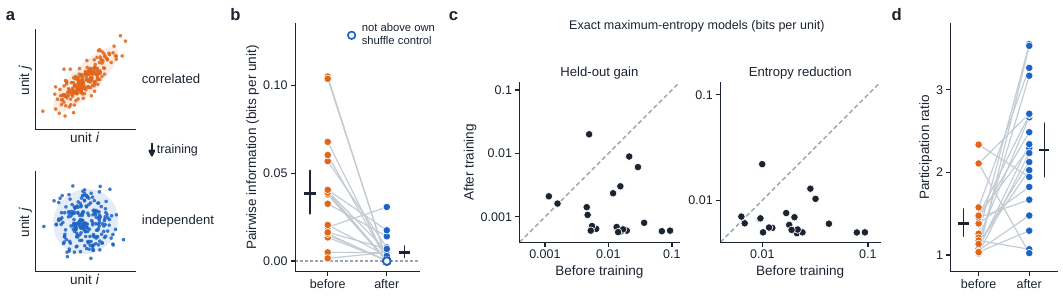}
\caption[Noise correlations weaken as recall becomes reliable.]{\textbf{Noise correlations weaken as recall becomes reliable.} \textbf{a,} Noise correlations. Each point represents the activity of two units on one trial with the same cue. A cloud elongated along the diagonal indicates correlated trial-to-trial fluctuations, whereas a round cloud indicates little linear correlation. Schematic.
\textbf{b,} Pairwise information at mid-delay before and after training: the gain in held-out prediction of each unit's binarized state from the other units' simultaneous states, beyond the cue, minus the same gain after shuffling each unit across same-cue trials (30 shuffles), in bits per unit. Open markers, networks whose pairwise information after training did not exceed their own shuffle control (empirical $P>0.05$; descriptive). One-sided sign test, $P=2.0\times10^{-4}$.
\textbf{c,} Exact pairwise maximum-entropy models of 16-unit subsets (three per network): improvement in held-out likelihood over a model of independent units (left) and entropy reduction produced by the pairwise terms (right), in bits per unit, before versus after training. Points below the identity line are lower after training; logarithmic axes; points are networks.
\textbf{d,} Participation ratio of the cue-conditioned covariance of unit activity at mid-delay, a measure of how many dimensions within-cue fluctuations occupy. One-sided sign test, $P=0.0013$.
In \textbf{b} and \textbf{d}, points are networks, grey lines join the same network and black bars are means with 95\% bootstrap intervals. $n=20$ networks. Other thresholds, trial counts and cohorts are in Extended Data Fig.~\ref{ed:static}.}
\label{fig:static}
\end{figure}

Correlated variability can affect how much information a population carries \cite{averbeck2006,morenobote2014}, and pairwise statistical models of population activity are designed to capture it \cite{schneidman2006}. Units that prefer the same cue can exhibit correlated activity across cues even when their trial-to-trial fluctuations are independent. We therefore examined noise correlations within each cue, that is, correlations between fluctuations around the mean activity evoked by the same cue \cite{averbeck2006,cohen2009} (Fig.~\ref{fig:static}a). We quantified these dependencies using a measure we call pairwise information. First, we predicted each unit's binarized state at mid-delay from cue identity alone. We then measured how much adding the simultaneous states of the other units improved prediction on held-out trials. We subtracted the corresponding improvement obtained after independently shuffling the activity of each unit across trials with the same cue (Methods). Recurrent noise was off in this analysis, so within-cue variability originated in the noise added to the input while the cue was shown. The measure therefore captures the extent to which variability originating in the input is shared across units after it has propagated through the network.

Training reduced the measured noise correlations (Fig.~\ref{fig:static}b). Pairwise information fell from 0.038 to 0.0049 bits per unit (means; lower in 18 of 20 networks; one-sided sign test, $P=2.0\times10^{-4}$), and fitting exact pairwise maximum-entropy models to subsets of 16 units confirmed this decline (held-out gain lower in 17 of 20 networks, $P=0.0013$; Fig.~\ref{fig:static}c). Within-cue fluctuations were also distributed across more dimensions after training (participation ratio 1.4 before and 2.3 after training; higher in 17 of 20 networks, $P=0.0013$; Fig.~\ref{fig:static}d). The decline was robust to the alternative binarization thresholds and trial counts tested. It also held in networks of 64 units (lower in 10 of 10) and in the distractor task (8 of 9; Extended Data Fig.~\ref{ed:static}). Pairwise information nonetheless remained above the corresponding shuffle control in 15 of 20 trained networks (empirical $P\le0.05$). Thus, recall improved even as the measured noise correlations weakened, but they were not eliminated in all networks.

\subsection*{Functional coupling is detectable before and after training}

\begin{figure}[!t]
\centering
\includegraphics[width=\textwidth,height=0.94\textheight,keepaspectratio]{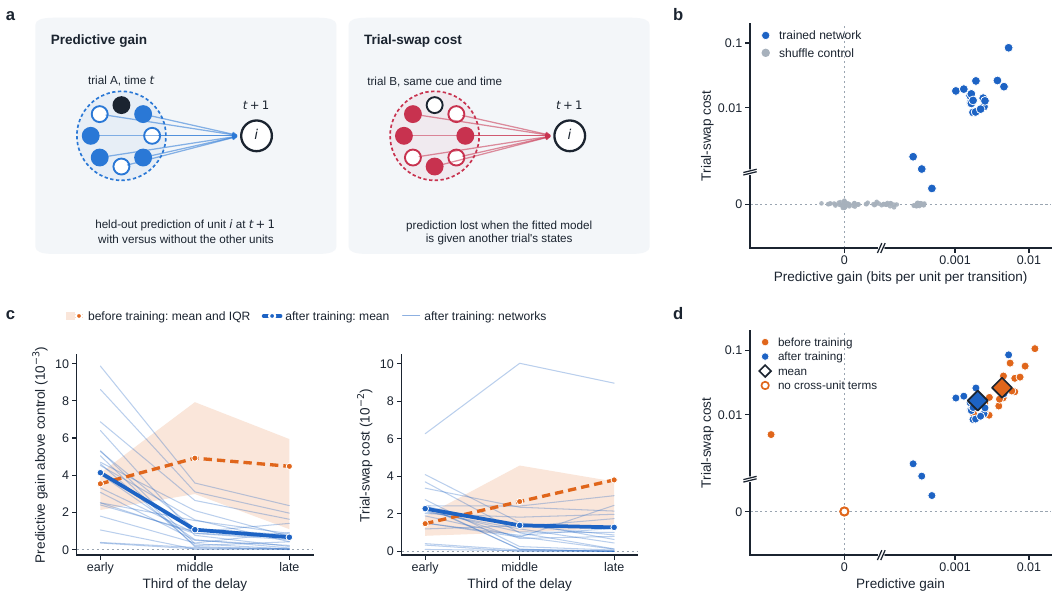}
\caption[Functional coupling is detectable before and after training.]{\textbf{Functional coupling is detectable before and after training.} \textbf{a,} Two tests on activity binarized at each unit's median. Predictive gain: the improvement in held-out prediction of each unit's next state when the other units' current states on the same trial are added to the cue, the time and the unit's own state (a kinetic Ising model). Trial-swap cost: the loss of prediction when the fitted model is given the other units' states from different trials with the same cue at the same time (100 swaps). Schematic.
\textbf{b,} Both measures after training, in bits per unit per transition; axes are linear near zero and logarithmic beyond the break marks. Grey points on the zero line are models refitted after shuffling each unit across trials with the same cue and time (10 per network). Holm-adjusted one-sided sign tests, $P=1.9\times10^{-6}$ for each.
\textbf{c,} Time course in the early, middle and late thirds of the 1,600-ms delay, before and after training: predictive gain in excess of the shuffle control (left) and trial-swap cost (right). After training, thin lines are networks and the thick line the mean; before training, the dashed line is the mean and shading the interquartile range. The early-versus-late comparison after training was planned; time courses before training are descriptive.
\textbf{d,} Both measures before and after training; diamonds are means. Open circles mark fits in which model selection retained no cross-unit terms, which gives exactly zero on both tests.
Points are networks. $n=20$ networks. Trial counts and other cohorts are in Extended Data Fig.~\ref{ed:temporal}.}
\label{fig:temporal}
\end{figure}

In a recurrent neural network, the activity of the population at one moment influences its activity at the next. A kinetic Ising model predicts each unit's next binary state from the current activity of the population \cite{roudi2011}. These statistical dependencies can be interpreted as measures of functional coupling between neurons, although the inferred couplings need not reflect the underlying recurrent connectivity \cite{dasfiete2020}. Whether recall depends on the trial-specific structure captured by these models is a separate question.

We first predicted each unit's next binarized state from the cue, the time in the delay and the unit's own current state. We then added the current states of all other units on the same trial (Fig.~\ref{fig:temporal}a; Methods). The improvement in prediction on held-out trials, which we call predictive gain, measures how much the rest of the population contributes to predicting each unit's subsequent activity. This measure is closely related to the residual dynamics used to infer recurrent computation from trial-to-trial variability \cite{galgali2023}.

Did the model benefit from information specific to the trial? To find out, we kept each fitted model fixed and supplied it with states of the other units drawn independently from different trials with the same cue at the same time. The resulting decrease in predictive performance, which we call the trial-swap cost, tests whether prediction benefits from the original trial-specific activity of the other units.

After training, both tests were positive in every network (predictive gain 0.0020 bits per unit per transition, 95\% confidence interval 0.0015--0.0026; trial-swap cost 0.017, 0.011--0.025; 20 of 20 networks for each; Holm-adjusted $P=1.9\times10^{-6}$; Fig.~\ref{fig:temporal}b). Trained populations therefore contain trial-specific structure that improves prediction of subsequent activity, as measured by a kinetic model of functional coupling. The measured functional coupling was strongest early in the delay and weakened as the delay progressed (early greater than late in 20 of 20 networks for the predictive gain and 17 of 20 for the trial-swap cost; Fig.~\ref{fig:temporal}c).

This predictive dependence was already present before training. Untrained networks had a higher predictive gain on average (0.0043 bits per unit per transition, higher than after training in 15 of 20 networks), but without the early peak (Fig.~\ref{fig:temporal}c,d). As with decodability, the presence of functional coupling does not establish that the network can recall the cue. Recurrent connections can propagate trial-to-trial deviations in activity even before the network learns the task. Results from the other two cohorts were partly consistent with these observations. In networks of 64 units, both measures were positive after training in all ten networks, but the predictive gain increased with training. In the distractor task the trial-swap cost was positive wherever the fitted model kept cross-unit terms (8 of 9 networks), but the predictive gain was not consistently positive (Extended Data Fig.~\ref{ed:temporal}). These analyses do not establish whether recall depends on the trial-specific structure the models detect. We next tested this directly using state replacement.

\subsection*{Recall survives recombination within an item but not substitution of another}

\begin{figure}[p]
\centering
\includegraphics[width=\textwidth,height=0.58\textheight,keepaspectratio]{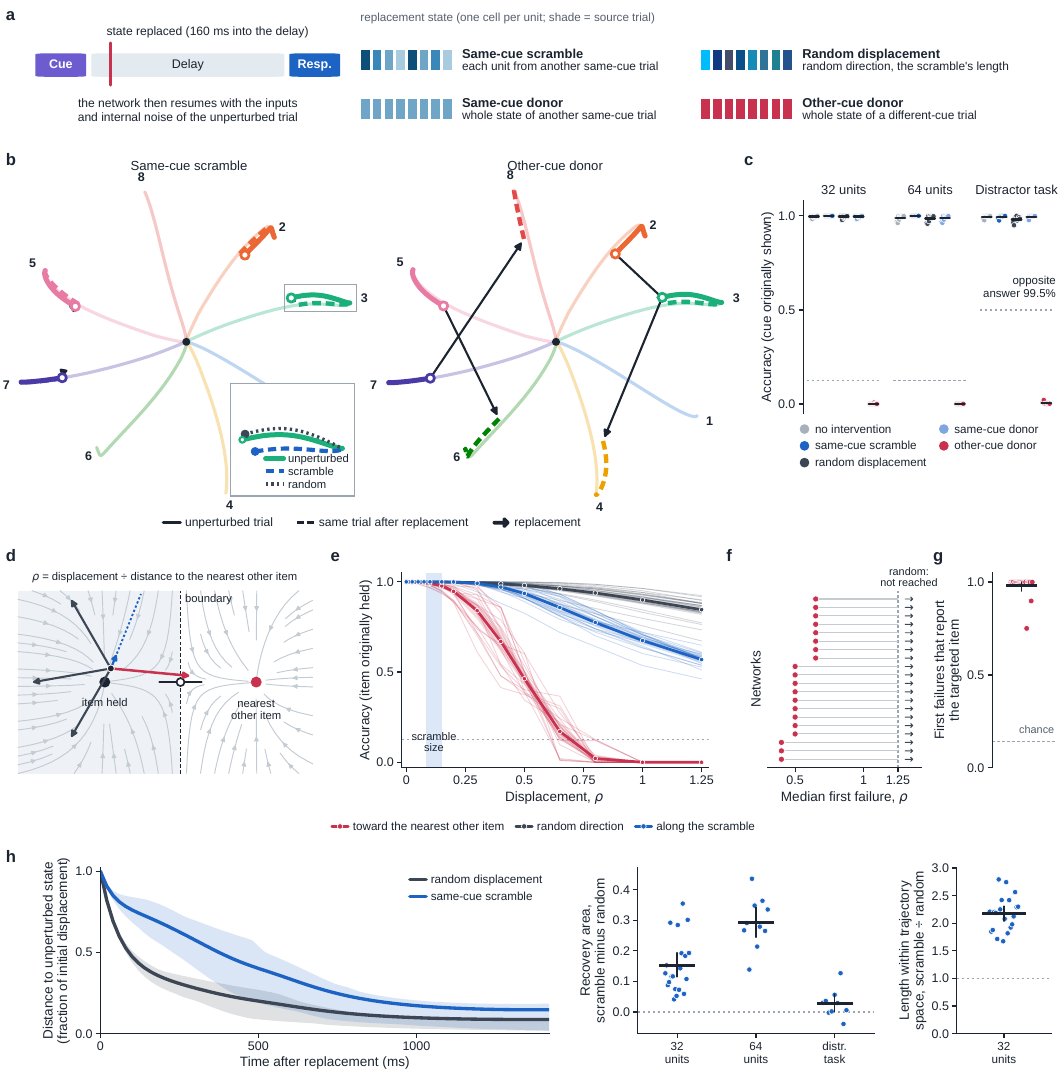}
\captionsetup{font={footnotesize,singlespacing},singlelinecheck=false,skip=5pt}
\caption{\textbf{Recall survives within-item recombination and is selectively sensitive to perturbation direction.}
\textbf{a,} Design. Each trial's population state is replaced once, 160~ms into the delay (distractor task: after the distractor), and the network resumes with the inputs and noise of its unperturbed continuation. Same-cue scramble: each state component takes its value from another trial with the same cue. Random displacement: a displacement of equal length in a random direction. Donors: the whole state of another trial with the same or a different cue.
\textbf{b,} Network~8 on its first two principal components: one trial of each of four cues, unperturbed (solid) and replaced (dashed; arrows, the replacement; faint lines, cue averages). Left, scramble, one trial enlarged with the random displacement (dotted); right, other-cue donor.
\textbf{c,} Accuracy relative to the correct report for the original trial (cue identity for delayed report; match/non-match for the distractor task). The percentage indicates how often the other-cue donor produced the opposite report in the distractor task.
\textbf{d,} Equal displacements toward the nearest other item (red), in random directions (grey) or along the state's own scramble (blue; solid, original size), on a schematic two-attractor system (dashed, basin boundary). $\rho$, displacement length relative to the distance to the nearest other item's average state.
\textbf{e,} Accuracy against $\rho$ on new, correctly recalled trials. Thin lines, networks; thick lines, means; band, median sizes of the original scrambles ($\rho=0.08$--$0.15$).
\textbf{f,} Median $\rho$ of first failure toward the nearest other item (Kaplan--Meier; sorted). Arrows, random directions: median not reached by $\rho=1.25$. One-sided exact sign test, $P=9.5\times10^{-7}$.
\textbf{g,} Fraction of first failures that reported the nearest other item; dashed line, chance among the other seven.
\textbf{h,} Left, distance from the unperturbed trajectory relative to the initial displacement (means, interquartile ranges). Middle, recovery area (mean distance over the rest of the delay), scramble minus random. Right, displacement length within the three-dimensional space of the cue-averaged trajectories, scramble relative to random (descriptive).
Points are networks; black bars, means with 95\% bootstrap intervals; thick curves, means. Networks: 20 (32 units), 10 (64 units) and 9 (distractor task) in \textbf{c} and \textbf{h} (middle); 20 in the remaining quantitative panels. Margins and displacement lengths, Extended Data Fig.~\ref{ed:grid}; every network, Extended Data Figs~\ref{ed:pert} and~\ref{ed:boundary}.}
\label{fig:perturbation}
\end{figure}

We replaced the population state 160~ms into the delay, during the early period when measured functional coupling was strongest. We then replayed the inputs and recurrent noise from the unperturbed trial to isolate the effect of state replacement on behaviour (Fig.~\ref{fig:perturbation}a).

In the same-cue scramble, we replaced each component of the population state with its value from another trial involving the same cue. Donor trials were selected independently for each component. The resulting population state therefore preserved the cue condition of every component, but disrupted their original trial-specific joint configuration. In machine-learning terms this is a resampling intervention within a hypothesized equivalence class \cite{geiger2021,chan2022}. One control displaced the state in a random direction by exactly the length of the scramble. Two further controls replaced the entire state with that of another trial involving either the same cue (same-cue donor) or a different cue (other-cue donor). The median length of the scramble was 5.5\% (range 4.4--7.6\%) of the distance to the other-cue donor's state. This intervention therefore tested whether recall depends on the trial-specific configuration of the population state at the scale of naturally occurring within-cue variation in these networks.

Recall survived the scramble. Under the primary intervention condition (full state replacement 160~ms into the delay), every network reported the original cue on every scrambled trial (2,400 trials in each of 20 networks; other times and strengths in Extended Data Fig.~\ref{ed:grid}a). The estimated accuracy losses were negative, indicating slightly higher accuracy after scrambling: $-0.3$ percentage points relative to unperturbed trials and $-0.4$ points relative to the random displacement (one-sided 95\% upper bounds $-0.1$ and $-0.2$; $n=20$ networks), within the 2-point margin of the noninferiority test (Fig.~\ref{fig:perturbation}c; Extended Data Fig.~\ref{ed:grid}d). A state from another cue, in contrast, almost eliminated correct recall of the original cue (mean accuracy 0.0004; Fig.~\ref{fig:perturbation}c). The population trajectories illustrate this distinction (Fig.~\ref{fig:perturbation}b; every network in Extended Data Fig.~\ref{ed:pert}). After scrambling, the population continued along the trajectory associated with the original cue, whereas replacing the state with an other-cue donor redirected the population onto that cue's trajectory. Tolerance also held in networks of 64 units and in the distractor task (Extended Data Fig.~\ref{ed:grid}d). In the distractor task, where the replacement was made after the distractor, substituting the state with one from a trial involving another sample led the networks to give the opposite match or non-match answer on 99.5\% of trials (Fig.~\ref{fig:perturbation}c).

When recall survived the scramble, did population activity return to its original trajectory? By the end of the delay, it had recovered only partially. Its distance from the unperturbed trajectory shrank more slowly than after the random displacement in all 20 networks (difference in recovery area 0.15, 95\% confidence interval 0.12--0.19; $P=9.5\times10^{-7}$; Fig.~\ref{fig:perturbation}h). One possible explanation is the alignment of the perturbation with the cue trajectories. The projection of the scramble onto the three-dimensional space of the cue-averaged trajectories was about twice as long as the corresponding projection of the random displacement (Fig.~\ref{fig:perturbation}h, right). The slower return also held in the 64-unit networks, though not in the distractor task.

Since the scramble drew only on trials with the same cue, it may also have removed some trial-specific noise. These results do not imply that arbitrary mixing of population states is harmless. The result establishes tolerance to this disruption of the trial-specific joint configuration at the scale of within-cue variation. It does not establish independence from recurrent coupling or from all trial-specific structure.

\subsection*{Tolerance to perturbations depends on their direction}

Could the small size of the scramble alone explain why recall survived? Moving the state a quarter of the way toward the other-cue donor's state reduced accuracy to 0.81. This displacement was about 4.5 times as long as the scramble. Moving halfway reduced accuracy to 0.17 (Extended Data Fig.~\ref{ed:grid}a,e). Compared with the scrambles, however, these displacements differed in both magnitude and direction.

To isolate the effect of direction, we compared displacements of equal length and measured how far the state could move in each direction before recall failed (Methods). We generated a new set of trials and selected those that the network recalled correctly without intervention. At 160~ms into the delay, we displaced each population state toward the average state of the nearest other item, in eight random directions or along the direction of the trial's own scramble. Displacement lengths were expressed as a fraction $\rho$ of the distance to the nearest other item's average state (Fig.~\ref{fig:perturbation}d).

For displacements toward the nearest other item, the median distance at which recall first failed ranged from $\rho=0.40$ to $0.65$ across networks (mean 0.545; Fig.~\ref{fig:perturbation}e). In random directions, this median was not reached in any network, even at the largest distance tested ($\rho=1.25$), where accuracy was still 0.85. The median was lower toward the other item in all 20 networks (one-sided exact sign test, $P=9.5\times10^{-7}$; Fig.~\ref{fig:perturbation}f; every network in Extended Data Fig.~\ref{ed:boundary}). At $\rho=0.5$, accuracy was 0.46 toward the other item and 0.98 in random directions. The resulting errors were also specific to the direction of the displacement: when movement toward the nearest other item first changed the report, the network reported that item in 98\% of cases (Fig.~\ref{fig:perturbation}g). Along the direction of the trial's own scramble, recall tolerated larger displacements than toward another item, but eventually degraded (accuracy 0.94 at $\rho=0.5$ and 0.57 at 1.25). Every original scramble, of median size $\rho=0.11$ (range 0.08--0.15 across networks), lay short of the point at which recall failed along its direction (Extended Data Fig.~\ref{ed:boundary}c).

The sampled directions reveal a region of tolerance around the state: recall is less robust to movement toward another item than to random displacements of the same length. These measurements do not map the full boundary of the region.

\subsection*{Distinct attractor and transient dynamics support discrete recall}

\begin{figure}[p]
\centering
\includegraphics[width=0.93\textwidth,height=0.70\textheight,keepaspectratio]{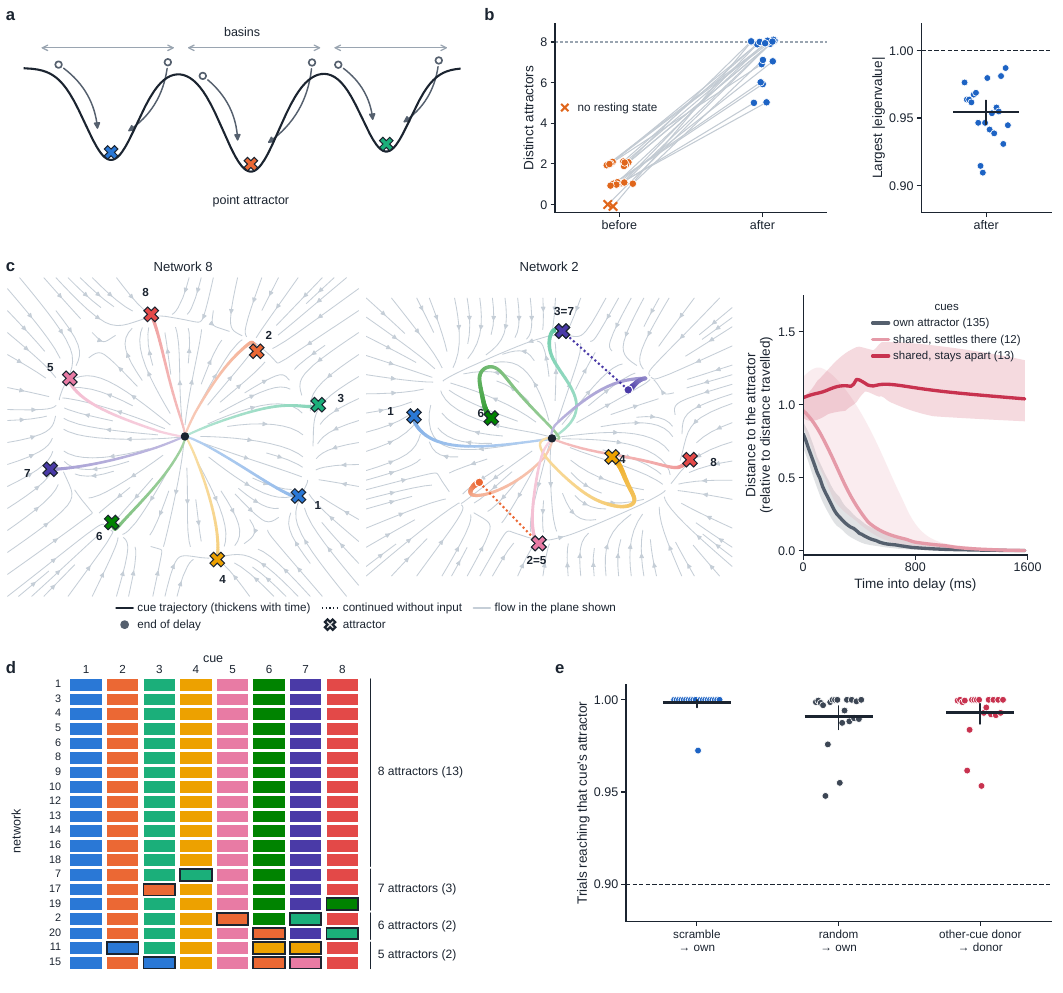}
\caption[Distinct attractor and transient dynamics support discrete recall.]{\textbf{Distinct attractor and transient dynamics support discrete recall.} \textbf{a,} Each network is run without input or noise from many starting states until activity comes to rest at a fixed point, which is a point attractor if small deviations from it die out; the states that flow to it form its basin. Each cue is assigned the attractor reached by most of its starting states. Schematic.
\textbf{b,} Left, number of distinct attractors reached by the eight cues before and after training; crosses, untrained networks in which activity did not come to rest; dashed line, one attractor per cue. Right, largest eigenvalue magnitude of the linearized dynamics at each trained network's attractors; below one (dashed line), small deviations shrink. Exact one-sided binomial test, $P=9.5\times10^{-7}$.
\textbf{c,} Left and middle, cue-averaged trajectories of networks~8 and~2 during the delay with the flow of the dynamics in the plane of their first two principal components (grey; a slice through the full dynamics). Lines thicken with time; filled circles, end of the delay; dotted lines, continuation without input; crosses, attractors labelled by cue (``3=7'': cues 3 and 7 share one). Right, distance between each cue's average state and the attractor it later reaches, relative to the median distance travelled from cue onset to the end of the delay. Grey, cues with an attractor of their own (135); red, cues that share one (light, the cue that settles there, 12; dark, the cues that stay apart, 13). Medians and interquartile ranges (descriptive).
\textbf{d,} Cue-to-attractor map for every trained network (rows) and cue (columns). Cells of one colour within a row share an attractor; outlined cells mark a cue that shares its attractor with an earlier cue. Brackets group networks by their number of attractors; row labels give the network.
\textbf{e,} Fraction of trials whose replaced state flows to the attractor of the original cue (same-cue scramble, random displacement) or of the donor's cue (other-cue donor), on new trials replaced as in Fig.~\ref{fig:perturbation}. Dashed line, criterion set before analysis (0.9).
Points are networks; black bars are means. $n=20$ networks.}
\label{fig:dynamics}
\end{figure}

We next examined whether convergence to a common attractor could explain why different states supported the same report. We ran each network from 1,000 starting states without input or noise. We identified the fixed points at which convergent trajectories eventually settled and tested whether small deviations from these points decayed (Fig.~\ref{fig:dynamics}a; Methods). A stable fixed point is a point attractor, and the states that flow to it form its basin \cite{sussillo2013}.

Training increased the number of distinct attractors reached from cue states. Before training, the population states associated with the eight cues led to at most two attractors in any network. In two networks, activity did not come to rest. After training, cue-associated states led to an average of 7.35 distinct attractors (more than before in 20 of 20 networks). Every fixed point reached from task states was stable (20 of 20 networks; largest eigenvalue magnitude 0.95 on average; exact binomial test, $P=9.5\times10^{-7}$; Fig.~\ref{fig:dynamics}b). The spoke-like trajectories in Fig.~\ref{fig:representation}e led toward these attractors (Fig.~\ref{fig:dynamics}c). For most cues, population activity approached its attractor within the first half of the delay and remained close to it (Fig.~\ref{fig:dynamics}c, right).

Attractor retention was consistent with the observed tolerance to scrambling. We repeated the replacements on a new set of trials and followed each replaced state forward. Virtually all scrambled states converged to the attractor of the original cue (retention 0.999; one-sided 95\% lower bound 0.996; criterion 0.90). The same was true of states after random displacement (0.991). In contrast, states imported from another cue generally converged to the attractor assigned to the donor cue (0.993; Fig.~\ref{fig:dynamics}e). For cues with distinct attractors, convergence to the same attractor offers an explanation for preserved recall without restoration of the original trajectory. The direction-dependent tolerance in Fig.~\ref{fig:perturbation}e--g is consistent with this explanation: recall often failed around halfway toward the nearest other item, whereas much larger random displacements were tolerated. The actual basin boundaries were not mapped in that experiment.

The number of attractors, however, differed among networks that all solved the task. Thirteen networks developed a separate attractor for each of the eight cues. The remaining seven developed only five to seven distinct attractors, meaning that some cues shared an attractor (Fig.~\ref{fig:dynamics}d). Shared attractors did not impair recall over the tested delays. Of the cues that shared an attractor, only one settled near it during the delay. The others remained farther away in a region of state space where activity changed little, allowing their population states to remain distinguishable at the time of the response (Fig.~\ref{fig:dynamics}c). Slow regions of this kind are a known alternative to fixed points for holding information in trained networks \cite{sussillo2013,ghazizadeh2021}. Thus, distinct reports need not correspond to distinct asymptotic basins. For cues that share an attractor, the finite-time dynamics can keep their states distinguishable when the response is due. Consistent with this interpretation, the direction of cue trajectories changed more during the delay in networks with fewer attractors (direction similarity 0.76 compared with 0.95 in networks with eight; Extended Data Fig.~\ref{ed:space}). Retention of the original cue's attractor after scrambling was complete in 19 of 20 networks, including six of the seven networks in which some cues shared an attractor. Of the 48,000 scrambled states, all 66 that reached another attractor came from a single network with five attractors (network~11; retention 0.97). For a cue that shares its attractor, however, arriving there does not by itself distinguish it from its partner.

The planned analysis did not establish that approach to an attractor explains the timing of functional coupling. If the early peak in coupling reflected the network approaching its attractors, we would expect this approach to be faster early than late in the delay. This was the case in only 14 of 20 networks ($P=0.058$; Extended Data Fig.~\ref{ed:settle}).

\subsection*{Continuous recall is more sensitive to tangential than orthogonal perturbations}

\begin{figure}[!t]
\centering
\includegraphics[width=\textwidth,height=0.94\textheight,keepaspectratio]{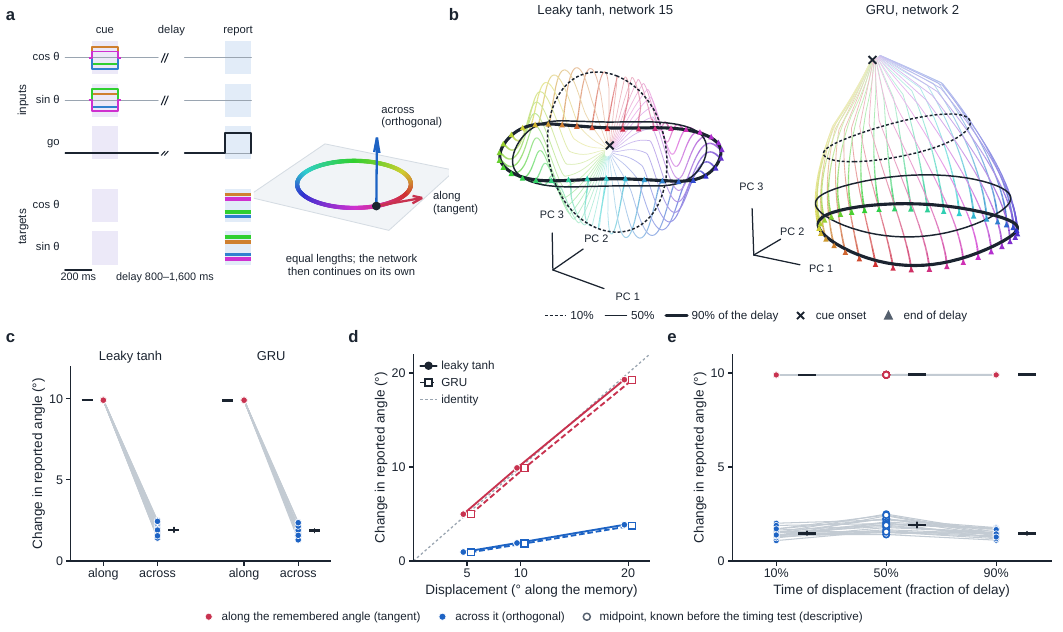}
\caption[Continuous recall is more sensitive to tangential than orthogonal perturbations.]{\textbf{Continuous recall is more sensitive to tangential than orthogonal perturbations.} \textbf{a,} Left, continuous delayed-report task: inputs ($\cos\theta$, $\sin\theta$ and the response signal) and targets for four example angles, coloured by angle; the delay is drawn with a break. Right, displacements of equal length along the local tangent to the ring of angle-specific states and orthogonal to that tangent. Schematic.
\textbf{b,} Trajectories of one leaky-tanh network (network~15) and one GRU (network~2) for 36 angles, from cue onset (cross) to the end of the 1,600-ms delay (triangles), coloured by angle, on the first three principal components of delay activity (PC~3 drawn at twice its scale). Black rings, the states of 360 angles at 10\%, 50\% and 90\% of the delay.
\textbf{c,} Change in reported angle after displacements of 10\textdegree{} along or across the ring at the middle of the delay. Each point is a network (mean over 72 angles, both signs and, across, eight directions); grey lines join the same network. One-sided exact sign tests, $P=9.5\times10^{-7}$ for each architecture.
\textbf{d,} Change in reported angle against displacement size, in degrees of angle along the ring (5\textdegree, 10\textdegree{} and 20\textdegree); means with 95\% bootstrap intervals; dashed line, identity.
\textbf{e,} Displacements of 10\textdegree{} at 10\%, 50\% and 90\% of the delay in the leaky-tanh networks, with the ring and its tangent re-estimated at each time. The planned test required the along-minus-across contrast to be positive at both 10\% and 90\% (20 of 20 networks, $P=9.5\times10^{-7}$); open markers, the midpoint, known before this test.
Black bars, means with 95\% bootstrap intervals. $n=20$ networks per architecture. More detail in Extended Data Fig.~\ref{ed:continuous}.}
\label{fig:continuous}
\end{figure}

Does the direction of a perturbation also matter when the remembered quantity varies continuously? To find out, we trained 20 additional leaky-tanh networks to remember an angle. Each cue specified an angle through its cosine and sine, and the network was required to report both values after the delay (Fig.~\ref{fig:continuous}a; Methods). All 20 learned the task (mean absolute error at most 1.24\textdegree{} on every delay; Extended Data Fig.~\ref{ed:continuous}a). Their population states for different angles formed an ordered ring in state space. The ring expanded and changed orientation during the first half of the delay and then changed relatively little (Fig.~\ref{fig:continuous}b).

If recall is more sensitive to movement along the ring than across it, tangential displacements should change the reported angle more than orthogonal displacements of equal length. At the middle of the delay, we estimated the local tangent to the ring at each tested angle. We then displaced the population state along that tangent or in eight random directions orthogonal to it. In both cases, we used the same displacement length, defined by the local tangent length corresponding to a given change in angle (Fig.~\ref{fig:continuous}a; Methods). A tangential displacement corresponding to 10\textdegree{} changed the reported angle by 9.9\textdegree, always in the direction of the displacement. Orthogonal displacements of equal length changed the reported angle by only 1.9\textdegree{} (Fig.~\ref{fig:continuous}c). The difference held in every network (20 of 20; one-sided exact sign test, $P=9.5\times10^{-7}$) and was also observed for displacements of 5\textdegree{} and 20\textdegree. For both directions, the change in the reported angle increased approximately in proportion to displacement length (Fig.~\ref{fig:continuous}d). Orthogonal displacements still produced small but measurable changes in the reported angle (median 1.6\textdegree, 95th percentile 4.8\textdegree; Extended Data Fig.~\ref{ed:continuous}c).

Because the ring evolved during the delay, we next asked whether this directional sensitivity was specific to the midpoint. We repeated the intervention at 10\% and 90\% of the delay, re-estimating the ring and its local tangent at each time. The difference in mean absolute report change between tangential and orthogonal displacements was similar at both times (8.4\textdegree{} at both times; positive at both in 20 of 20 networks; $P=9.5\times10^{-7}$; Fig.~\ref{fig:continuous}e).

To test whether this directional sensitivity depended on the recurrent update rule, we trained 20 networks of gated recurrent units (GRUs) \cite{cho2014} on the same task. Their update-gate bias was initialized to facilitate learning over the long delays (Methods). All 20 learned the task. Applying the same midpoint perturbation test to these networks produced nearly identical changes in the reported angle: 9.9\textdegree{} for tangential displacements and 1.9\textdegree{} for orthogonal displacements, with the difference positive in 20 of 20 networks ($P=9.5\times10^{-7}$; Fig.~\ref{fig:continuous}c,d). In both architectures, the extent to which a perturbation altered the recalled angle depended on its direction relative to the population representation of the angle.

\subsection*{Robust recall can persist without complete recovery of population activity}

\begin{figure}[p]
\centering
\includegraphics[width=0.97\textwidth,height=0.70\textheight,keepaspectratio]{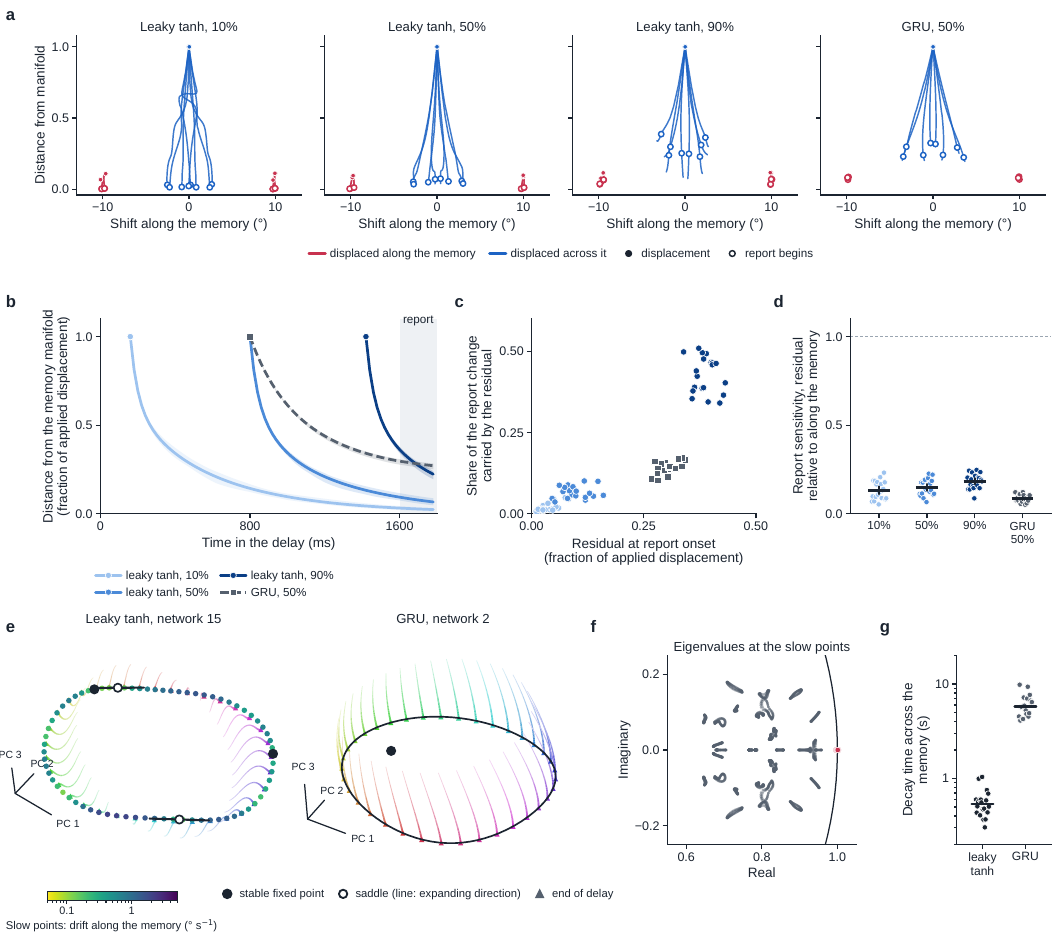}
\caption[Robust recall can persist without complete recovery of population activity.]{\textbf{Robust recall can persist without complete recovery of population activity.} \textbf{a,} Displaced states of network~15 (leaky tanh) at 10\%, 50\% and 90\% of the delay and of network~2 (GRU) at 50\%, followed to the end of the report: distance from the ring of undisplaced states at the same moment, as a fraction of the applied displacement, against the shift along the ring, for displacements of 10\textdegree{} along (red) or across (blue) the ring at four angles; small filled circles, displaced states; open circles, first step of the report.
\textbf{b,} Distance from the ring after displacements across it, as a fraction of the applied displacement, through the rest of the trial; means and interquartile ranges over networks; markers, time of displacement; grey band, the report.
\textbf{c,} Distance from the ring when the report begins against the share of the change in report carried by that remaining displacement (linear decomposition; Methods).
\textbf{d,} Sensitivity of the report, per unit length, to the remaining displacement relative to its sensitivity along the ring (1, equal sensitivity); black bars, means with 95\% bootstrap intervals.
\textbf{e,} Trajectories from the middle to the end of the delay (triangles) for 36 angles in the networks of \textbf{a}, coloured by angle, on the first three principal components (PC~3 at twice its scale). Leaky tanh: slow points at the end of the delay, coloured by drift speed along the ring; filled and open circles, stable fixed points and saddles; black lines, the saddles' expanding directions, which lie along the ring. GRU: black line, the states at the end of the delay; filled circle, the single stable fixed point.
\textbf{f,} Eigenvalues of the linearized dynamics at the slow points of network~15; red, the eigenvalue of largest magnitude at each point; black line, the unit circle.
\textbf{g,} Decay time of the slowest mode other than the one along the ring, at the states at the end of the delay (logarithmic axis); black bars, geometric means.
Points are networks. Distances are to the undisplaced states interpolated between the 360 angles. All panels are descriptive. $n=20$ networks per architecture.}
\label{fig:mechanism}
\end{figure}

Why did orthogonal perturbations have so little effect on recall? The population state might return toward the ring before the response. The report might also be relatively insensitive to any displacement that remains. To examine their relative contributions, we followed every displaced state to the end of the trial, measuring its distance from the ring of undisplaced states at the same moment and its position along that ring (Fig.~\ref{fig:mechanism}a; Methods).

In the leaky-tanh networks, the distance from the ring decreased following orthogonal displacements. When the report began, 3.3\% of the initial displacement remained off the ring following a perturbation at 10\% of the delay, and 9.7\% following a midpoint perturbation (Fig.~\ref{fig:mechanism}b). However, complete recovery toward the ring was not required for the report to remain largely unchanged. After a perturbation at 90\% of the delay, 39\% of the initial displacement remained off the ring at the beginning of the report and 22\% remained at its end. Nevertheless, the change in the reported angle was no larger than after an early perturbation (1.5\textdegree). In GRUs, 30\% of the initial displacement remained off the ring at report onset after a midpoint perturbation.

At report onset, the point on the ring nearest to the perturbed state could correspond to an angle different from the original cue. This effective shift along the ring explained most of the variation in changes to the reported angle ($r^2=0.998$ at 10\%, 0.992 at 50\% and 0.98 in GRUs, with slopes near 1; Extended Data Fig.~\ref{ed:continuous}f). The report was much less sensitive to the remaining off-ring displacement. Per unit length, its sensitivity was approximately one-fifth to one-twelfth of its sensitivity to movement along the ring (Fig.~\ref{fig:mechanism}d). The local sensitivity decomposition attributed 2\% and 7\% of the change in the report to the residual off-ring displacement after perturbations at 10\% and 50\% of the delay in leaky-tanh networks, respectively, and 14\% after midpoint perturbations in GRUs. After late perturbations (90\% of the delay) in leaky-tanh networks, when much of the displacement remained, the estimated contribution increased to 43\% (Fig.~\ref{fig:mechanism}c). The decomposition thus distinguishes two contributions to the small report changes after orthogonal perturbations: a shift along the ring and the report's sensitivity to the remaining off-ring displacement.

The two architectures exhibited different dynamical solutions (Fig.~\ref{fig:mechanism}e--g). In the leaky-tanh networks, the population states at the end of the delay lay near a ring of slow points, similar to structures identified in networks trained on related tasks \cite{driscoll2024}. Along the ring, activity drifted by less than 10\textdegree{} s$^{-1}$ everywhere and by less than 1\textdegree{} s$^{-1}$ over 61\% of its length. We also identified a small number of isolated fixed points (4.4 per network, half of them stable). The slowest mode of the linearized dynamics was closely aligned with the ring's tangent (eigenvalue magnitude and absolute cosine with the tangent both 1.00). The estimated decay time of the slowest remaining mode, excluding this tangential mode, was 0.56~s (range 0.30--1.04~s). Despite this, the ring generally did not satisfy our operational criterion for a continuous attractor: in 19 of 20 networks, stretches wider than 15\textdegree{} exhibited drift faster than 1\textdegree{} s$^{-1}$ (Methods). In GRUs, the estimated transverse decay time was approximately ten times longer (6.0~s; range 4.1--9.8~s). The slowest points of the dynamics lay far from the population states representing the angle, and each network had a single stable fixed point off the ring. The GRUs thus maintained the angle through slow dynamics, without an attracting ring being identified by our analysis. Their tolerance to orthogonal displacements was consistent with particularly low sensitivity of the reported angle to the residual off-ring displacement (sensitivity ratio 0.09).

\section*{Discussion}

What must neural activity preserve for recall? In the delayed cue report task, the network had to distinguish the cues when it responded, even though the precise pattern of activity could vary from trial to trial. For continuous memory, the report changed most when a perturbation moved the state along the direction encoding the angle. Neither the information available to a decoder nor the ability to predict subsequent activity established which changes would affect recall. Direct interventions revealed similar patterns of sensitivity in networks with different dynamics.

Decodability and statistical dependence are useful measures of population organization, but neither establishes which changes a memory can tolerate. Untrained networks retained cue information that a linear decoder could recover almost perfectly, although their own reports were at chance. Training improved the generalization of decoding across time and delay lengths while reducing the concentration of cue information in individual units. This is consistent with work showing that a stable population code can coexist with changing activity \cite{druckmann2012,murray2017}. Pairwise and kinetic models are likewise useful for studying neuronal interactions \cite{schneidman2006,roudi2011}, even though inferred couplings need not reflect recurrent connectivity \cite{dasfiete2020}. Our results show a complementary limitation: noise correlations declined as recall improved, and the predictive dependence captured by the kinetic models was present before training. The decline in noise correlations parallels observations during learning and attention in cortex \cite{gu2011,cohen2009}, and trial-to-trial residuals can inform analyses of recurrent dynamics \cite{galgali2023}. However, these observations alone do not determine whether recall depends on the measured statistical structure. The same-cue scramble addressed that question directly. Recall survived the disruption of the trial-specific joint configuration of the population state at the scale of within-cue variability.

The matched-distance interventions clarify what this tolerance means. For discrete memory, the population state could be displaced considerably farther in random directions than toward another item before recall failed. When a displacement toward another item first changed the report, the new report usually corresponded to the targeted item. For continuous memory, each degree of displacement along the local tangent to the ring shifted the reported angle by nearly one degree. Orthogonal displacements of equal length had a much smaller effect. The contrast persisted at different times during the delay in leaky networks and was reproduced at mid-delay in gated networks. The undisturbed trajectories show how population states vary with the remembered item. The interventions reveal which changes to those states affect recall. The tests characterize recall under specific perturbation directions, intervention times and magnitudes, but do not establish a complete partition of state space.

Attractor dynamics explain much of this organization in the discrete task. For most cues, activity converged to an item-specific stable fixed point, consistent with attractor accounts of working memory \cite{compte2000,wang2001,wimmer2014,inagaki2019}. Retention of the assigned attractor after scrambling provides a plausible explanation for preserved recall despite incomplete recovery of the unperturbed trajectory, particularly for cues with their own attractor. However, seven of the twenty networks solved the task with fewer than eight distinct attractors. In these networks, cues that shared an attractor could remain distinguishable over the trained delays because not all cue-associated states converged to the attractor before the response was made. Some instead remained in slow regions of state space. This provides a finite-time alternative to separate attractor basins and illustrates how stable decoding can coexist with dynamic activity \cite{stokes2013,stroud2023,liu2025}. It also suggests a testable prediction: cues sharing an attractor may become confusable if the delay is extended sufficiently beyond the trained range. That prediction remains to be tested under the delayed-report task.

The continuous-memory experiments distinguish dynamical recovery from report sensitivity more directly. Continuous-attractor theory predicts persistence of displacements along a ring of stable states and decay of displacements across it \cite{compte2000,wimmer2014}. The leaky networks exhibited related behaviour, although the ring was generally composed of slow points and isolated fixed points rather than an ideal continuous attractor \cite{darshan2022,sagodi2024}. Even when much of the off-ring displacement remained at response onset following a late perturbation, the change in the reported angle was small. Complete transverse recovery was therefore not necessary to keep changes in the reported angle small. Gated networks showed almost the same directional sensitivity as leaky networks despite a much longer estimated transverse decay time and the absence of an attracting ring in the fixed-point analysis. The descriptive decomposition of changes in the report indicated that the low sensitivity of the reported angle to residual off-ring displacements helped account for this robustness. Thus, similar behavioural responses to perturbations can arise from different contributions of dynamical contraction and readout sensitivity.

Different circuit configurations can support similar functions in biological systems \cite{prinz2004}, and independently trained networks or different recurrent architectures can implement a task in different ways \cite{maheswaranathan2019,turner2021,pagan2025,tolmachev2025}. Our results illustrate this principle in terms of how networks respond to perturbations. Networks may differ in the number of attractors or the rate of transverse relaxation yet exhibit similar sensitivity to changes in the population state associated with memory content. Comparisons based on representational geometry or dynamical structure \cite{kriegeskorte2008,kornblith2019,ostrow2023} capture important aspects of those solutions. Comparing their responses to matched perturbations adds a complementary functional perspective. Similar responses to the sampled perturbations do not imply that the networks possess identical sets of recall-equivalent states or that their underlying dynamical structures are interchangeable.

These findings suggest a way to refine neural perturbation experiments. Optogenetic perturbation of premotor cortex can be followed by recovery of the original endpoint or a switch to another endpoint and action \cite{li2016,inagaki2019}. Motor cortical activity can also vary along dimensions that leave output unchanged \cite{kaufman2014}. Neurons can be targeted according to their selectivity \cite{daie2021}. One could therefore compare perturbations along an estimated memory-coding direction with equally large perturbations orthogonal to it. Measuring both how population activity evolves following a perturbation and the error in the resulting behaviour could help distinguish dynamical recovery from low behavioural sensitivity to residual changes in population activity. Our results predict that some orthogonal perturbations may be tolerated even without complete recovery by response onset. The same distinction may inform studies of representational drift \cite{driscoll2017,rule2019}, although establishing equivalence in a changing biological population requires additional evidence.

For artificial networks, the experiments provide a complementary approach to interpretability. Probing can establish the availability of information without showing that a model uses it \cite{hewitt2019,ravichander2021,belinkov2022}. State replacement tests a more specific hypothesis: whether different internal states realize the same task-level variable under the tested continuation, as in causal abstraction \cite{geiger2021,geiger2025}. The same-cue scramble is a resampling intervention of this kind \cite{chan2022}; at the primary setting, the report was preserved on every scrambled trial in the 20 main networks. The continuous-memory experiments extend this approach by examining a memory coordinate defined locally by a distributed direction in state space \cite{geiger2024}. Directly manipulating the full state allows the changes to be specified without assuming that a chosen projection captures all relevant structure, an important concern in subspace interventions \cite{makelov2024}. Equivalence with respect to the report is nevertheless conditional on the intervention time, subsequent inputs and noise. In the match-to-sample task, for example, the report depends on the relationship between the remembered sample and the subsequent probe. The same report under one continuation need not imply the same memory content under every continuation, and continuous recall requires a graded measure of equivalence rather than exact equality.

Several features of the study limit how far the results generalize. We trained the networks with input noise alone. Adding recurrent noise during training could change the solutions they learn. The networks were small (32 or 64 units) and the tasks involved one of eight discrete items, with or without a distractor, or one continuous angle. Only the midpoint perturbation was tested in gated networks. The matched-distance experiments sampled a restricted set of directions, and the mechanistic decomposition of continuous recall was descriptive. Finally, no neural recordings were analysed. Our implications for brains are therefore hypotheses, and testing them would require sufficiently accurate estimates of the population representation and control over the induced perturbations.

In these networks, recall depended on preserving the distinctions needed to report the remembered item when the response was due. Neither the original activity pattern nor a particular arrangement of attractors was essential across all networks. Decoding reveals what information an observer can recover. Perturbing the population and following its subsequent activity helps distinguish which changes affect recall from the dynamics that make other changes tolerable.

\section*{Methods}

\subsection*{Study design}

Every statistical test was specified before the networks it was applied to were analysed. Hypotheses, metrics, thresholds, time points and tests were developed on five discovery networks (seeds 0--4). Before the twenty confirmatory networks (seeds 5--24) were trained, the training protocol and code were fixed in a dated, version-controlled protocol file containing cryptographic hashes of the code. Each analysis protocol was fixed in the same way before the corresponding analysis was performed.

All inferential results come from the confirmatory networks, which are numbered 1--20 in the figures (network $k$ is seed $k+4$). The two generalization cohorts followed the same protocol-development and analysis sequence. Measures introduced to describe the state-space views (direction similarity, displacement within the trajectory space, settling distance and displacement relative to the other-cue donor) were defined after the planned analyses and are reported descriptively. No excluded network was replaced. The independently trained network is the unit of replication throughout; trials, units, cues and time points are never treated as independent samples. Some quantities are named differently in the code and the released results; a table in the code repository maps these names to the corresponding manuscript terminology.

Four experiments were added after the confirmatory analyses to address questions that remained open: the matched-distance boundary, displacements along and across a continuous memory, the same displacements early and late in the delay, and their replication at mid-delay in networks of gated recurrent units. For each experiment, the protocol, networks, perturbation directions and distances, technical validity criteria and inferential rule were fixed in the version-controlled project before any of its outcomes were inspected. The analysis programs withheld scientific outputs until the entire cohort had been processed. Development networks (continuous task, seeds 200--204; gated networks, seeds 300--304) served only to establish that the networks could be trained and their geometry estimated, and never entered inference; the confirmatory cohorts were seeds 205--224 and 305--324, numbered 1--20 within each architecture. Two technical changes were made before any outcome was seen. A numerical diagnostic was added to the boundary experiment, but did not lead to the exclusion of any network. An update-gate bias was introduced for the gated networks because they did not learn the long delays with default initialization (Training).

The midpoint result for the continuous task was known before the timing test and was excluded from it. Finally, a descriptive analysis of how displaced states evolved, of the sensitivity of the report and of the slow dynamics of the continuous networks was specified after the causal results were known but before these quantities were computed. An earlier version of it, which measured distances to the nearest of the 360 undisplaced states, is reproduced exactly (Extended Data Fig.~\ref{ed:continuous}e).

\subsection*{Network model}

The leaky-tanh networks consisted of $N$ recurrent rate units with continuous-time dynamics discretized using the Euler method. Its state $\mathbf{x}_t\in\mathbb{R}^N$ evolved as
\begin{equation}
\mathbf{x}_{t+1}=(1-\alpha)\,\mathbf{x}_t+\alpha\left(W_{\mathrm{rec}}\,\mathbf{r}_t+W_{\mathrm{in}}\,\mathbf{u}_t+\mathbf{b}\right)+\sqrt{\alpha}\,\sigma\,\boldsymbol{\xi}_t,\qquad \mathbf{r}_t=\tanh(\mathbf{x}_t),
\label{eq:rnn}
\end{equation}
where $\mathbf{u}_t$ is the input, $\alpha=\Delta t/\tau=0.2$ (time step $\Delta t=20$~ms, time constant $\tau=100$~ms), $\boldsymbol{\xi}_t\sim\mathcal{N}(0,I)$ and $\sigma$ is the standard deviation of recurrent noise. The output was read from the updated rates, $\mathbf{z}_t=W_{\mathrm{out}}\,\mathbf{r}_{t+1}+\mathbf{b}_{\mathrm{out}}$. The state started at $\mathbf{x}_0=\mathbf{0}$ on every trial. Recurrent weights were initialized from $\mathcal{N}(0,1/N)$, input and output weights from a Xavier-uniform distribution, and biases at zero. We refer to $\mathbf{x}_t$ as the population state and to $\mathbf{r}_t$ as unit activity. Decoding, noise-correlation and kinetic analyses used $\mathbf{r}_t$; replacements, recovery distances, fixed points, approach to attractors and state-space projections used $\mathbf{x}_t$. The original networks had $N=32$ units. A second cohort had $N=64$ units and was otherwise identical in model and training; in it we repeated the noise-correlation analysis (without the exact models), the kinetic analysis and the primary state replacement.

For the continuous task, the same model was used without recurrent noise, with three inputs and two outputs, $\mathbf{z}_t=W_{\mathrm{out}}\tanh(\mathbf{x}_t)+\mathbf{b}_{\mathrm{out}}$. The gated networks used a single layer of 32 gated recurrent units \cite{cho2014},
\begin{equation}
\begin{aligned}
\mathbf{g}^{r}_t&=\sigma\!\left(W_{ir}\mathbf{u}_t+\mathbf{b}_{ir}+W_{hr}\mathbf{h}_{t-1}+\mathbf{b}_{hr}\right),\qquad
\mathbf{g}^{z}_t=\sigma\!\left(W_{iz}\mathbf{u}_t+\mathbf{b}_{iz}+W_{hz}\mathbf{h}_{t-1}+\mathbf{b}_{hz}\right),\\
\mathbf{n}_t&=\tanh\!\left(W_{in}\mathbf{u}_t+\mathbf{b}_{in}+\mathbf{g}^{r}_t\odot\left(W_{hn}\mathbf{h}_{t-1}+\mathbf{b}_{hn}\right)\right),\qquad
\mathbf{h}_t=(1-\mathbf{g}^{z}_t)\odot\mathbf{n}_t+\mathbf{g}^{z}_t\odot\mathbf{h}_{t-1},
\end{aligned}
\end{equation}
with $\mathbf{z}_t=W_{\mathrm{out}}\mathbf{h}_t+\mathbf{b}_{\mathrm{out}}$ and $\mathbf{h}_0=\mathbf{0}$; the hidden state $\mathbf{h}_t$ is the population state of these networks.

\subsection*{Tasks}

\textit{Delayed report.} Each trial began with 200~ms without input, followed by one of eight cues for 200~ms, a delay of 800, 1,200 or 1,600~ms and a 200-ms response period. The input had nine channels: eight one-hot cue channels and a response signal that was on only during the response period. Gaussian noise (s.d.\ 0.05) was added to the cue channels while the cue was present; during the delay the input was exactly zero, so the memory had to be held by the recurrent dynamics alone. The network reported the cue through eight output units. Its answer was the cue corresponding to the output unit with the highest mean value over the response period.

\textit{Delayed match-to-sample with a distractor.} A sample (one of eight stimuli, 200~ms) was followed by a delay of 800--1,600~ms that contained a 100-ms distractor, then a probe (200~ms) and a response period (200~ms). The distractor began at a random point between 25\% and 65\% of the delay and was drawn uniformly from the eight stimuli, independently of the sample, so it could coincide with the sample. The probe matched the sample on half of the trials and was otherwise drawn from the seven other stimuli. Sample, distractor and probe used the same eight input channels, and the network gave a two-way match or non-match answer. Input noise (s.d.\ 0.05) was present during the sample, distractor and probe. For analysis, the distractor began at 40\% of the delay, and the delay was 1,600~ms except where delay lengths were compared (800, 1,200 and 1,600~ms).

\textit{Continuous delayed report.} Timing was as in the delayed-report task. The cue was an angle $\theta$ drawn uniformly from $[0,2\pi)$ and shown for 200~ms on two channels as $(\cos\theta,\sin\theta)$, with Gaussian noise (s.d.\ 0.05) while it was present; a third channel, the response signal, was on only during the response period, and the input was exactly zero during the delay. The network reported $(\cos\theta,\sin\theta)$ on two outputs, and the reported angle was the four-quadrant inverse tangent of the two outputs averaged over the response period.

\subsection*{Training}

For the discrete memory tasks, networks were trained without recurrent noise using Adam \cite{kingma2015} (learning rate $10^{-3}$, weight decay $10^{-5}$, batch size 256, gradient norm clipped at 1) to minimize the cross-entropy between the outputs and the correct answer, averaged over the response period only. For the delayed-report task, each trial's delay was drawn uniformly from the three lengths. For the distractor task, delays were drawn uniformly between 40 and 80 time steps and batches were balanced across samples and match conditions. Performance was evaluated every 100 updates on fixed, balanced validation sets. Training stopped 500 updates after validation accuracy had reached 0.97 on every delay (and, for the distractor task, 0.95 in each response class) at three consecutive evaluations, or after 8,000 (delayed report) or 15,000 (distractor task) updates.
With recurrent noise set to zero during training, the recurrent state updates were deterministic given the noisy inputs. Recurrent noise was introduced only during selected analyses (Recurrent noise during analysis).

For the continuous memory task, both leaky-tanh and gated networks were trained using the same optimizer and training settings (batch size 256, Adam with learning rate $10^{-3}$, weight decay $10^{-5}$, gradient norm clipped at 1) to minimize the squared error between the outputs and $(\cos\theta,\sin\theta)$ over the response period, with the delay drawn from the three lengths. Validation used 512 trials per delay every 100 updates. Training continued for exactly 500 updates after the mean absolute error of the reported angle had been at most 10\textdegree{} on every delay at three consecutive evaluations, up to 8,000 updates. All 20 networks of each architecture met this criterion. Gated networks with the default initialization failed to learn the long delays during development; their update-gate bias was therefore initialized at $+3$ (on the hidden side; input side 0), which lengthens the initial memory time scale. This choice was fixed with the confirmatory protocol, before any intervention had been implemented.

A network counted as trained if its final accuracy was at least 0.95 on every delay (and, for the distractor task, at least 0.90 in each response class). All twenty confirmatory networks and all ten 64-unit networks met this criterion. Of ten planned distractor-task networks, one did not (seed 101); it was excluded under the pre-specified rule before any population analysis and was not replaced, leaving nine. For every network we analysed the parameters at initialization, before the first update, and at the end of training.

\subsection*{Recurrent noise during analysis}

Decoding and equal-time analyses were performed without recurrent noise ($\sigma=0$). Within-cue variability in these analyses therefore arose from the input noise during cue presentation. Analyses of how activity evolves from one moment to the next, and the replacements, required trial-to-trial variability in the recurrent state, so they used a small recurrent noise calibrated in advance on a separate set of trials. From the candidates $\sigma\in\{0.0005, 0.001, 0.002, 0.003, 0.005, 0.008\}$ we selected the largest value at which every trained network still performed with at least 95\% accuracy, and used it for networks before and after training. This gave $\sigma=0.001$ for the 32-unit networks and $\sigma=0.003$ for the 64-unit networks. For the distractor task the candidates extended only to 0.005; performance stayed above the criterion across this range, so the same rule selected $\sigma=0.005$.

\subsection*{Decoding and temporal generalization}

We fitted multinomial logistic regression decoders (L2 penalty, $C=1$, features standardized on the training trials) to unit activity, using 250 trials per cue, 70\% of them for fitting and 30\% for testing, with splits stratified by cue. Pointwise decoders were fitted and tested at each sampled moment (every 40~ms) of trials with the 1,600-ms delay. For temporal generalization \cite{king2014}, a decoder fitted at one moment of the delay was tested at every other moment on the held-out trials, giving a $40\times40$ matrix spanning 0--1,560~ms after delay onset; the summary for each network was the mean off-diagonal accuracy. To assess whether a single decoder generalized across delay lengths, we fitted it using activity at the last time step of two delay lengths and tested it at the last time step of the third. We then averaged the resulting accuracies across the three held-out lengths. As a descriptive control, a pooled decoder was fitted to the last time step of all three delay lengths together and tested on held-out trials of each. The single-unit analysis (secondary) repeated the decoding for each unit separately at the middle of the delay and recorded the fraction of units that reached at least 75\% accuracy and the mean single-unit accuracy. In the distractor task, the same analyses were applied to the last time step before the probe across delay lengths and to all moments between the end of the distractor and the probe.

\subsection*{Population geometry}

To visualize the population, we averaged the state trajectories of each cue over trials (the unperturbed trials of the replacement experiment) and projected them onto the first three principal components of these eight cue-averaged trajectories between cue onset and the end of the response, computed separately for each network before and after training. Figures show the first two components. To quantify whether cues kept their direction, we took for each cue its position relative to the mean over cues at 200~ms into the delay and at the end of the delay, in the three-component projection, and computed the cosine between these two vectors, averaged over cues.

\subsection*{Noise correlations at a single moment}

Units that respond to the same cue co-vary across cues even when they act independently, so noise correlations were measured within a cue. At the middle of the 1,600-ms delay (1,200 trials per cue, no recurrent noise), each unit's activity was binarized, $s_i\in\{0,1\}$, at its median over the fitting trials. For each unit we fitted two logistic regression models: an independent model that predicts $s_i$ from the cue alone, and a pairwise model that adds the simultaneous states of all other units,
\begin{equation}
\log\frac{P(s_i=1)}{P(s_i=0)}=h_{i,c}+\sum_{j\neq i}J_{ij}\,s_j .
\label{eq:pll}
\end{equation}
This conditional form is the pseudolikelihood of a cue-dependent pairwise maximum-entropy (Ising) model \cite{besag1975,schneidman2006}. Trials were split 60/20/20 into fitting, validation and test sets, stratified by cue; the L2 penalty of each model was chosen on the validation set from $C\in\{0.03,0.1,0.3,1,3,10,100\}$, and the model was then refitted on fitting and validation trials together. The pairwise gain was the difference in held-out log-likelihood between the pairwise and independent models, averaged over test trials and units and expressed in bits per unit. Because a flexible model can improve its held-out predictions for reasons unrelated to noise correlations, we repeated the procedure 30 times after shuffling each unit independently across trials with the same cue. This preserves each unit's cue-dependent distribution but disrupts its trial-by-trial relationship to the other units. We reused the penalties chosen on the real data for these shuffled fits. Pairwise information, our measure of noise correlations, is the real gain minus the mean shuffled gain. To describe whether noise correlations remained after training, we counted the networks whose real gain exceeded their shuffled gains at an empirical $p\le0.05$, with $p=(1+\#\{\text{shuffled}\ge\text{real}\})/31$; this count was descriptive. As a secondary measure of how widely within-cue fluctuations were shared, defined with the decoding analysis, we computed the participation ratio of the cue-conditioned covariance of unit activity at mid-delay.

To check that the result did not depend on predicting one unit at a time, we fitted exact pairwise maximum-entropy models, $P(\mathbf{s}\mid c)\propto\exp(\mathbf{h}_c^{\top}\mathbf{s}+\sum_{i<j}J_{ij}s_is_j)$, to three randomly chosen 16-unit subsets per network (the same subsets before and after training), enumerating all $2^{16}$ patterns to compute the partition function. We report their held-out log-likelihood gain over independent models and the reduction in entropy produced by the pairwise terms, both averaged over subsets and expressed in bits per unit. In the distractor task (800 trials per sample), the analysis was made at 75\% of the delay, after the distractor, and was conditioned on the combination of sample and distractor (64 conditions) rather than on the sample alone, because both could shape the state at that moment. As planned checks of measurement, we repeated the primary analysis with activity binarized at zero instead of the median and with nested subsets of 100, 300 and 600 trials per cue.

\subsection*{Functional coupling across time}

We fitted kinetic Ising models of binarized activity \cite{roudi2011} to 300 trials per cue with recurrent noise. Transitions from time $t$ to $t+1$ were sampled every 40~ms, with $t$ running from 80 to 1,480~ms after delay onset (36 transition times), and each unit was binarized at its median over the fitting trials. A baseline model predicted each unit's next binarized state without access to the current states of the other units, using an intercept for every combination of cue and time and the unit's own current state. The kinetic Ising model added the current states of the other units on the same trial,
\begin{equation}
\log\frac{P\big(s_i(t+1)=1\big)}{P\big(s_i(t+1)=0\big)}=\beta_{i,c,t}+a_i\,s_i(t)+\sum_{j\neq i}K_{ij}\,s_j(t).
\label{eq:kinetic}
\end{equation}
Whole trials were split 60/20/20 by cue. The L2 penalty on self-terms was chosen on the validation trials with the baseline model, from $\{10^{-5},10^{-4},10^{-3},10^{-2},10^{-1}\}$; the L2 penalty on cross-unit terms was then chosen from $10^{-5}$ to $10^{2}$ together with the option of removing all cross-unit terms ($K=0$), so model selection could retain the baseline model if the cross-unit terms did not improve prediction on the validation data. Models were refitted on fitting and validation trials together before testing. The predictive gain was the held-out log-likelihood of the kinetic Ising model minus that of the baseline, in bits per unit per transition. As a control, the fit, including selection of the cross-unit penalty, was repeated ten times after each source unit had been shuffled independently across trials with the same cue and time (the shuffle control).

A positive predictive gain indicates that the other units improve prediction, but does not establish that their trial-specific activity contributes to this improvement. To test this, we kept each fitted kinetic Ising model fixed and replaced, on the test trials, the current states of the source units with their states on randomly permuted trials with the same cue at the same time, each unit permuted independently (100 swaps). The trial-swap cost was the resulting mean loss of held-out log-likelihood. To describe the time course, transitions were divided into the early, middle and late thirds of the delay, and the gain in excess of the shuffle control and the trial-swap cost were computed within each third. In the distractor task, the analysis covered the interval between the distractor and the probe, and the baseline was conditioned on sample, distractor and time together. As a planned check, the primary analysis was repeated with nested subsets of 100 and 200 trials per cue.

\subsection*{Replacing the population state}

Trained networks were run on 300 trials per cue with recurrent noise, and the full noise sequence of every trial was stored. At 10\% of the 1,600-ms delay (160~ms), the state $\mathbf{x}_{t_0}$ of every trial was replaced by $\tilde{\mathbf{x}}_{t_0}$, and the network was resumed from $t_0+1$ with exactly the same inputs and noise as the unperturbed continuation, so that any difference in behaviour could arise only from the replaced state. Four replacements were compared. In the same-cue scramble, each state component was taken from another trial with the same cue, with donor trials sampled independently across components (a random permutation without fixed points, applied separately to each unit within each cue); each state component therefore retained a value from the same cue condition while the original trial-specific joint configuration was disrupted. This is a resampling intervention in the sense of ref.~\cite{geiger2021}. In the random displacement, the state was moved in a random direction by exactly the distance of that trial's scramble,
\begin{equation}
\tilde{\mathbf{x}}=\mathbf{x}+\lVert\mathbf{x}^{\mathrm{scr}}-\mathbf{x}\rVert\,\frac{\boldsymbol{\eta}}{\lVert\boldsymbol{\eta}\rVert},\qquad \boldsymbol{\eta}\sim\mathcal{N}(0,I).
\end{equation}
In the same-cue and other-cue donors, the whole state was replaced by the state of another trial with the same cue or with the next cue in the cue order. In the distractor task, the replacement was made at 75\% of the delay, after the distractor; the scramble mixed trials with the same sample, and the other-sample donor was taken from a trial whose sample implied the opposite answer to the upcoming probe. We verified that resuming without a replacement reproduced the original states (maximum absolute difference below $2\times10^{-6}$) and that random displacements matched the scramble distance to the same tolerance.

Accuracy was scored against the correct report for the original trial. Before analysis, tolerance was defined as a loss of accuracy of less than two percentage points, required both relative to the unperturbed continuation and relative to the random displacement.

To relate the size of each replacement to the separation between items, we divided, for each network, the mean length of the scramble's displacement by the mean length of the other-cue donor's displacement on the same trials (descriptive). To describe the return of the trajectory, we computed for each trial the distance between the perturbed and unperturbed states at each subsequent step, divided by the initial displacement, and summarized it as the mean over the remainder of the delay (the recovery area); the planned contrast compared this area between the scramble and the random displacement.

To ask where each displacement pointed, we projected the scramble and the random displacement of the example trials onto the three-component space of the cue-averaged trajectories (Population geometry) and computed the ratio of their lengths within it (median over trials; descriptive). Replacements were also made at 50\% and 90\% of the delay and at partial strengths, $\mathbf{x}+a(\tilde{\mathbf{x}}-\mathbf{x})$ with $a\in\{0.25,0.5,0.75\}$, and we recorded the change in output margin (the correct output minus the strongest other output, averaged over the response period); these are reported descriptively.

\subsection*{Fixed points, attractors and basins}

We ran each network without input or noise in double precision from 1,000 starting states: the cue-averaged states at 10\%, 50\% and 90\% of the delay, 720 states from individual trials and 256 random states matched to the mean and spread of delay activity. Relaxation continued for up to 4,000 steps, far beyond the 80-step delay, with convergence defined by satisfaction of the fixed-point equation below to within $10^{-6}$. Converged states were grouped by single linkage at a distance of $10^{-3}$, and each group was refined, starting from its mean, to a fixed point $\mathbf{x}^{*}$ satisfying $\mathbf{x}^{*}=W_{\mathrm{rec}}\tanh(\mathbf{x}^{*})+\mathbf{b}$ to within $10^{-9}$ with Powell's hybrid root-finding method; roots within $10^{-6}$ of one another were merged. A fixed point was locally stable, that is, a point attractor, if every eigenvalue of the Jacobian of the update,
\begin{equation}
J=(1-\alpha)\,I+\alpha\,W_{\mathrm{rec}}\,\mathrm{diag}\!\left(1-\tanh^{2}\mathbf{x}^{*}\right),
\end{equation}
had magnitude below one, so that small deviations shrink. A fixed point reached from task states was counted as used by the task. Each cue was assigned the fixed point reached by most of its task-derived starting states (its assigned attractor). A network passed the stability test if it had at least one fixed point used by the task and all such points were stable. To test whether replaced states stay in the basin of their cue, we repeated the replacements of the previous section with the same construction on a new set of trials (different cue order and input noise), relaxed each replaced state in the same way and assigned it to a fixed point if it converged, lay within 0.05 of the nearest refined fixed point and that point was stable. Retention was the fraction of all trials that reached the attractor of their original cue; trials that were not assigned remained in the denominator. Before analysis, the mean retention across networks was required to exceed 90\% at its lower one-sided 95\% bound. 

\subsection*{Approach to the attractors}

To test whether the early concentration of functional coupling reflected settling toward the attractors, we measured, for each cue with an assigned attractor, the distance $d(t)$ between its state averaged over the trials of the kinetic analysis and its attractor on the transitions used in that analysis, and its proportional rate of approach, $\log[d(t)/d(t+1)]$, averaged within each third of the delay and over cues. The planned test required faster approach early than late across networks. Separately, and descriptively, we took the cue-averaged state at the end of the delay (300 trials per cue, the unperturbed trials of the replacement experiment), iterated the input-free, noise-free dynamics from it for 4,000 steps and measured the distance of each cue's average state from the resulting fixed point throughout the delay, in the three-component projection and relative to the median distance travelled from cue onset to the end of the delay in that network. Grouping these fixed points at a distance of 0.05 in the three-component projection reproduced the number of distinct attractors of the fixed-point analysis in every network. Cues that shared an attractor were identified from the archived cue-to-attractor assignment.

\subsection*{Matched-distance boundary}

In the 20 trained 32-unit networks, a new balanced set of 100 trials per cue was run with the recurrent noise of the replacement experiment, and inputs and noise were stored. At 160~ms into the 1,600-ms delay, the centroid $\mathbf{c}_q$ of each cue was its average state over all trials. Trials that the network recalled correctly without intervention were displaced, $\tilde{\mathbf{x}}=\mathbf{x}+\rho\,d_{\mathrm{ref}}\,\mathbf{v}$, where $d_{\mathrm{ref}}=\min_{q\neq y}\lVert\mathbf{x}-\mathbf{c}_q\rVert$ is the distance to the nearest other cue's centroid and $\mathbf{v}$ a unit direction, and resumed with the same inputs and noise. Directions pointed toward the nearest other centroid (primary), toward each of the seven other centroids (secondary), in eight random directions fixed by network and direction index (primary control) and along the trial's own same-cue scramble (reference), at $\rho\in\{0,0.025,0.05,0.075,0.1,0.15,0.2,0.3,0.4,0.5,0.65,0.8,1,1.25\}$. For each trial and direction, the first failure was the smallest $\rho$ at which the network no longer reported the original cue, right-censored if recall held at 1.25. Within each network, the median first failure of each direction family was estimated with the Kaplan--Meier method \cite{kaplan1958}, pooling the random directions, which were not treated as independent replicates. The primary test asked, with a one-sided exact sign test across networks, whether the median toward the nearest other item was smaller than the median in random directions, the ordering being taken from censoring where the random median was not reached. Accuracy at $\rho=0.2$, 0.3, 0.4 and 0.5 was compared as a planned sensitivity analysis. We also recorded which item was reported at the first failure toward the nearest other item and whether the size of each trial's original scramble lay below the first failure along its own direction. Technical validity criteria required exact continuation (maximum error $2\times10^{-6}$), displacement lengths within $2\times10^{-6}$ of their targets, unchanged behaviour at $\rho=0$ and accuracy of at least 0.95 without intervention. The boundary was mapped only along these families of directions, not throughout the state space.

\subsection*{Displacements along and across a continuous memory}

For each continuous-task network, the noise-free states of 360 trials with angles 1\textdegree{} apart were computed for the 1,600-ms delay. At the time of intervention, the tangent of this ring at angle $\theta$ was estimated as $\mathbf{T}(\theta)=[\mathbf{x}(\theta+1^\circ)-\mathbf{x}(\theta-1^\circ)]/(2\pi/180)$, and a displacement of $\delta$ degrees had length $r=\lVert\mathbf{T}(\theta)\rVert\,\delta\pi/180$, the local tangent length corresponding to $\delta$. At 72 angles 5\textdegree{} apart, the state was displaced by $r$ in either sign along the unit tangent, or along each of eight random Gaussian directions with the tangent projected out (fixed seeds), for $\delta=10^\circ$ (primary), 5\textdegree{} and 20\textdegree, and the network was resumed without noise with the remaining inputs. The change in report was measured against the undisplaced trial.

For each network, the contrast $D$ was the mean absolute change after displacements along the tangent minus that after displacements across it, and the planned test was a one-sided exact sign test of $D>0$ across networks, at the middle of the delay (50\%) for both architectures. For the timing test the ring and its tangent were re-estimated at 10\% and 90\% of the delay, and the test required $\min(D_{10\%},D_{90\%})>0$. Technical validity criteria required a report error below 10\textdegree{} without displacement, tangents of non-zero length, orthogonality and length matching to within $10^{-6}$ and $2\times10^{-6}$, respectively, and exact continuation.

\subsection*{Following displaced states}

For the mechanistic analysis the networks were reimplemented in double precision, and every displacement of the previous section was repeated, reproducing the committed mean changes in report to within $2\times10^{-5}$ degrees in every network. For each displaced state and each subsequent time step we computed its distance from the undisplaced trial and its distance from the ring of the 360 undisplaced states at the same step, interpolated quadratically between neighbouring angles, together with the angle of the nearest point on the ring; distances are given as fractions of the applied displacement.

The sensitivity of the reported angle $\phi$ to the state at the last step of the delay, $\mathbf{s}=\partial\phi/\partial\mathbf{x}$, was computed exactly by propagating the Jacobians of the update through the response period from each undisplaced state. The displacement remaining at that step was split into its component along the tangent of the ring and the remainder, and the change in report predicted by each part was $\mathbf{s}$ applied to it (for 10\textdegree{} displacements, the sum reproduced the actual changes with $r^2\ge0.996$ for every network; cohort means $\ge0.998$). The sensitivity ratio was the report's sensitivity per unit length to the remainder divided by its sensitivity along the tangent.

To describe the slow dynamics, we linearized the delay dynamics (input zero) along the undisplaced states and, from each of the 72 states at the end of the delay, found the slowest point in the hyperplane orthogonal to the local tangent by minimizing $q(\mathbf{x})=\tfrac12\lVert F(\mathbf{x})-\mathbf{x}\rVert^2$ \cite{sussillo2013}, where $F$ is one step of the dynamics; its speed divided by the length of the tangent gave the drift along the ring in degrees per second. Isolated fixed points were found by unconstrained minimization of $q$ from the same states ($q<10^{-14}$; points closer than 0.001 of the ring's radius merged) and classified by the eigenvalues of their Jacobian. A rule fixed before these quantities were computed reserved the term continuous attractor for rings whose slow points (drift below 1\textdegree{} s$^{-1}$) left no gap wider than 15\textdegree{} in at least 15 of 20 networks; one of the 20 leaky-tanh networks and none of the GRUs met it.

\subsection*{State-space views}

State-space figures replay the replacement experiment exactly (same checkpoints, trials, noise and replacements) and reproduce its archived accuracies and recovery areas to within $10^{-6}$. Flow fields show the one-step change of the noise-free, input-free dynamics, $\alpha(W_{\mathrm{rec}}\tanh\mathbf{x}+\mathbf{b}-\mathbf{x})$, evaluated on a grid in the plane of the first two principal components through the mean state and projected onto that plane; they are a slice through the full dynamics. For the continuous networks, principal components were computed from the delay states of all 360 angles. All views are low-dimensional projections and were used for illustration and description only.

\subsection*{Statistics}

For each planned comparison across networks, we used an exact one-sided sign test on the per-network values or differences, discarding exact ties, and estimated the mean with a percentile bootstrap over networks (100,000 resamples).

Where two measures jointly defined a result (decoding across time and across delays; predictive gain and trial-swap cost), their $P$ values were adjusted with the Holm procedure \cite{holm1979} and both had to pass. Tolerance to replacement was tested as noninferiority: the one-sided 95\% upper bound of the bootstrap distribution of the accuracy loss had to lie below two percentage points, separately for each of the two comparisons, and both had to pass. Stability of the fixed points used by the task was tested with an exact one-sided binomial test of the number of networks that passed against a chance rate of one half. The boundary, continuous-memory and timing tests were one-sided exact sign tests across the 20 networks of each cohort; the analysis of displaced states and slow dynamics is descriptive. Comparisons were classed in advance as primary, secondary or descriptive; descriptive analyses, including all time courses before training, the state-space measures and the settling distances, carry no significance tests. Significance was assessed at $\alpha=0.05$. Values in the text are means across networks unless stated otherwise. Exact $P$ values are given in the text and legends, and the per-network values behind every comparison are provided with the source data (Data availability).

\subsection*{Software}

Networks were trained with PyTorch 2.13 \cite{paszke2019} (CUDA 13.0) in single precision on an NVIDIA RTX 4090 graphics processor. The fixed-point analysis, the state-space replays and the analysis of displaced states in the continuous networks ran in double precision on a central processor. Analyses used Python 3.11 with NumPy 2.3 \cite{harris2020}, SciPy 1.16 \cite{virtanen2020} and scikit-learn 1.7 \cite{pedregosa2011}.

\subsection*{Data availability}

All data analysed in this study were generated through numerical simulations. Trained network parameters, per-network results and numerical source data for all figures will be made publicly available no later than publication of the peer-reviewed article.

\subsection*{Code availability}

The code used for network training, experimental interventions, data analysis, statistical evaluation and figure generation, together with the trained networks, will be made publicly available at \url{https://github.com/daisondarlan/recurrent-memory-population} and archived at Zenodo upon publication. It is available to editors and reviewers during peer review.

\subsection*{Author contributions}

D.D. conceived the study, developed the methodology, implemented 
the experiments, performed the analyses, and drafted the manuscript. 
A.A. contributed to scientific discussions, interpretation of the 
results, and manuscript revision. R.M. supervised the research 
and contributed to scientific discussions and manuscript revision. 
All authors reviewed and approved the final manuscript.

\subsection*{Funding}

This research was supported by Basic Science Research Program through the National Research Foundation of Korea (NRF) funded by the Ministry of Education (RS-2026-25480755).

\subsection*{Acknowledgements}

We thank Prof. Nima Khalighinejad (Department of Experimental 
Psychology, University of Oxford) for his constructive 
feedback on the manuscript, 
particularly regarding the conceptual framing, 
generalisability of the findings, and interpretation 
of the causal results.

\subsection*{Competing interests}

The authors declare no competing interests.


\begingroup\small
\bibliographystyle{unsrtnat}
\bibliography{References}

@article{stokes2013,
  author  = {Stokes, Mark G. and Kusunoki, Makoto and Sigala, Natasha and Nili, Hamed and Gaffan, David and Duncan, John},
  title   = {Dynamic coding for cognitive control in prefrontal cortex},
  journal = {Neuron},
  year    = {2013},
  volume  = {78},
  number  = {2},
  pages   = {364--375},
  doi     = {10.1016/j.neuron.2013.01.039}
}

@article{murray2017,
  author  = {Murray, John D. and Bernacchia, Alberto and Roy, Nicholas A. and Constantinidis, Christos and Romo, Ranulfo and Wang, Xiao-Jing},
  title   = {Stable population coding for working memory coexists with heterogeneous neural dynamics in prefrontal cortex},
  journal = {Proceedings of the National Academy of Sciences},
  year    = {2017},
  volume  = {114},
  number  = {2},
  pages   = {394--399},
  doi     = {10.1073/pnas.1619449114}
}

@article{rule2019,
  author  = {Rule, Michael E. and O'Leary, Timothy and Harvey, Christopher D.},
  title   = {Causes and consequences of representational drift},
  journal = {Current Opinion in Neurobiology},
  year    = {2019},
  volume  = {58},
  pages   = {141--147},
  doi     = {10.1016/j.conb.2019.08.005}
}

@article{wimmer2014,
  author  = {Wimmer, Klaus and Nykamp, Duane Q. and Constantinidis, Christos and Compte, Albert},
  title   = {Bump attractor dynamics in prefrontal cortex explains behavioral precision in spatial working memory},
  journal = {Nature Neuroscience},
  year    = {2014},
  volume  = {17},
  number  = {3},
  pages   = {431--439},
  doi     = {10.1038/nn.3645}
}

@article{inagaki2019,
  author  = {Inagaki, Hidehiko K. and Fontolan, Lorenzo and Romani, Sandro and Svoboda, Karel},
  title   = {Discrete attractor dynamics underlies persistent activity in the frontal cortex},
  journal = {Nature},
  year    = {2019},
  volume  = {566},
  number  = {7743},
  pages   = {212--217},
  doi     = {10.1038/s41586-019-0919-7}
}

@article{stroud2023,
  author  = {Stroud, Jake P. and Watanabe, Kei and Suzuki, Takafumi and Stokes, Mark G. and Lengyel, M{\'a}t{\'e}},
  title   = {Optimal information loading into working memory explains dynamic coding in the prefrontal cortex},
  journal = {Proceedings of the National Academy of Sciences},
  year    = {2023},
  volume  = {120},
  number  = {48},
  pages   = {e2307991120},
  doi     = {10.1073/pnas.2307991120}
}

@article{liu2025,
  author  = {Liu, Chenghao and Jia, Shuncheng and Liu, Hongxing and Zhao, Xuanle and Li, Chengyu T. and Xu, Bo and Zhang, Tielin},
  title   = {Recurrent neural networks with transient trajectory explain working memory encoding mechanisms},
  journal = {Communications Biology},
  year    = {2025},
  volume  = {8},
  pages   = {137},
  doi     = {10.1038/s42003-024-07282-3}
}

@article{druckmann2012,
  author  = {Druckmann, Shaul and Chklovskii, Dmitri B.},
  title   = {Neuronal circuits underlying persistent representations despite time varying activity},
  journal = {Current Biology},
  year    = {2012},
  volume  = {22},
  number  = {22},
  pages   = {2095--2103},
  doi     = {10.1016/j.cub.2012.08.058}
}

@article{driscoll2017,
  author  = {Driscoll, Laura N. and Pettit, Noah L. and Minderer, Matthias and Chettih, Selmaan N. and Harvey, Christopher D.},
  title   = {Dynamic reorganization of neuronal activity patterns in parietal cortex},
  journal = {Cell},
  year    = {2017},
  volume  = {170},
  number  = {5},
  pages   = {986--999.e16},
  doi     = {10.1016/j.cell.2017.07.021}
}

@article{li2016,
  author  = {Li, Nuo and Daie, Kayvon and Svoboda, Karel and Druckmann, Shaul},
  title   = {Robust neuronal dynamics in premotor cortex during motor planning},
  journal = {Nature},
  year    = {2016},
  volume  = {532},
  number  = {7600},
  pages   = {459--464},
  doi     = {10.1038/nature17643}
}

@article{daie2021,
  author  = {Daie, Kayvon and Svoboda, Karel and Druckmann, Shaul},
  title   = {Targeted photostimulation uncovers circuit motifs supporting short-term memory},
  journal = {Nature Neuroscience},
  year    = {2021},
  volume  = {24},
  number  = {2},
  pages   = {259--265},
  doi     = {10.1038/s41593-020-00776-3}
}

@article{schneidman2006,
  author  = {Schneidman, Elad and Berry, Michael J. and Segev, Ronen and Bialek, William},
  title   = {Weak pairwise correlations imply strongly correlated network states in a neural population},
  journal = {Nature},
  year    = {2006},
  volume  = {440},
  number  = {7087},
  pages   = {1007--1012},
  doi     = {10.1038/nature04701}
}

@article{averbeck2006,
  author  = {Averbeck, Bruno B. and Latham, Peter E. and Pouget, Alexandre},
  title   = {Neural correlations, population coding and computation},
  journal = {Nature Reviews Neuroscience},
  year    = {2006},
  volume  = {7},
  number  = {5},
  pages   = {358--366},
  doi     = {10.1038/nrn1888}
}

@article{gu2011,
  author  = {Gu, Yong and Liu, Sheng and Fetsch, Christopher R. and Yang, Yun and Fok, Sam and Sunkara, Adhira and DeAngelis, Gregory C. and Angelaki, Dora E.},
  title   = {Perceptual learning reduces interneuronal correlations in macaque visual cortex},
  journal = {Neuron},
  year    = {2011},
  volume  = {71},
  number  = {4},
  pages   = {750--761},
  doi     = {10.1016/j.neuron.2011.06.015}
}

@article{cohen2009,
  author  = {Cohen, Marlene R. and Maunsell, John H. R.},
  title   = {Attention improves performance primarily by reducing interneuronal correlations},
  journal = {Nature Neuroscience},
  year    = {2009},
  volume  = {12},
  number  = {12},
  pages   = {1594--1600},
  doi     = {10.1038/nn.2439}
}

@inproceedings{hewitt2019,
  author    = {Hewitt, John and Liang, Percy},
  title     = {Designing and interpreting probes with control tasks},
  booktitle = {Proceedings of the 2019 Conference on Empirical Methods in Natural Language Processing and the 9th International Joint Conference on Natural Language Processing (EMNLP-IJCNLP)},
  year      = {2019},
  pages     = {2733--2743},
  publisher = {Association for Computational Linguistics},
  doi       = {10.18653/v1/D19-1275}
}

@article{belinkov2022,
  author  = {Belinkov, Yonatan},
  title   = {Probing classifiers: promises, shortcomings, and advances},
  journal = {Computational Linguistics},
  year    = {2022},
  volume  = {48},
  number  = {1},
  pages   = {207--219},
  doi     = {10.1162/coli_a_00422}
}

@article{elazar2021,
  author  = {Elazar, Yanai and Ravfogel, Shauli and Jacovi, Alon and Goldberg, Yoav},
  title   = {Amnesic probing: behavioral explanation with amnesic counterfactuals},
  journal = {Transactions of the Association for Computational Linguistics},
  year    = {2021},
  volume  = {9},
  pages   = {160--175},
  doi     = {10.1162/tacl_a_00359}
}

@inproceedings{geiger2021,
  author    = {Geiger, Atticus and Lu, Hanson and Icard, Thomas and Potts, Christopher},
  title     = {Causal abstractions of neural networks},
  booktitle = {Advances in Neural Information Processing Systems},
  year      = {2021},
  volume    = {34},
  pages     = {9574--9586}
}

@article{sussillo2013,
  author  = {Sussillo, David and Barak, Omri},
  title   = {Opening the black box: low-dimensional dynamics in high-dimensional recurrent neural networks},
  journal = {Neural Computation},
  year    = {2013},
  volume  = {25},
  number  = {3},
  pages   = {626--649},
  doi     = {10.1162/NECO_a_00409}
}

@article{mante2013,
  author  = {Mante, Valerio and Sussillo, David and Shenoy, Krishna V. and Newsome, William T.},
  title   = {Context-dependent computation by recurrent dynamics in prefrontal cortex},
  journal = {Nature},
  year    = {2013},
  volume  = {503},
  number  = {7474},
  pages   = {78--84},
  doi     = {10.1038/nature12742}
}

@article{barak2017,
  author  = {Barak, Omri},
  title   = {Recurrent neural networks as versatile tools of neuroscience research},
  journal = {Current Opinion in Neurobiology},
  year    = {2017},
  volume  = {46},
  pages   = {1--6},
  doi     = {10.1016/j.conb.2017.06.003}
}

@article{yang2019,
  author  = {Yang, Guangyu Robert and Joglekar, Madhura R. and Song, H. Francis and Newsome, William T. and Wang, Xiao-Jing},
  title   = {Task representations in neural networks trained to perform many cognitive tasks},
  journal = {Nature Neuroscience},
  year    = {2019},
  volume  = {22},
  number  = {2},
  pages   = {297--306},
  doi     = {10.1038/s41593-018-0310-2}
}

@article{richards2019,
  author  = {Richards, Blake A. and Lillicrap, Timothy P. and Beaudoin, Philippe and Bengio, Yoshua and Bogacz, Rafal and Christensen, Amelia and Clopath, Claudia and Costa, Rui Ponte and de Berker, Archy and Ganguli, Surya and others},
  title   = {A deep learning framework for neuroscience},
  journal = {Nature Neuroscience},
  year    = {2019},
  volume  = {22},
  number  = {11},
  pages   = {1761--1770},
  doi     = {10.1038/s41593-019-0520-2}
}

@article{yangwang2020,
  author  = {Yang, Guangyu Robert and Wang, Xiao-Jing},
  title   = {Artificial neural networks for neuroscientists: a primer},
  journal = {Neuron},
  year    = {2020},
  volume  = {107},
  number  = {6},
  pages   = {1048--1070},
  doi     = {10.1016/j.neuron.2020.09.005}
}

@article{doerig2023,
  author  = {Doerig, Adrien and Sommers, Rowan P. and Seeliger, Katja and Richards, Blake and Ismael, Jenann and Lindsay, Grace W. and Kording, Konrad P. and Konkle, Talia and van Gerven, Marcel A. J. and Kriegeskorte, Nikolaus and Kietzmann, Tim C.},
  title   = {The neuroconnectionist research programme},
  journal = {Nature Reviews Neuroscience},
  year    = {2023},
  volume  = {24},
  number  = {7},
  pages   = {431--450},
  doi     = {10.1038/s41583-023-00705-w}
}

@article{prinz2004,
  author  = {Prinz, Astrid A. and Bucher, Dirk and Marder, Eve},
  title   = {Similar network activity from disparate circuit parameters},
  journal = {Nature Neuroscience},
  year    = {2004},
  volume  = {7},
  number  = {12},
  pages   = {1345--1352},
  doi     = {10.1038/nn1352}
}

@inproceedings{maheswaranathan2019,
  author    = {Maheswaranathan, Niru and Williams, Alex H. and Golub, Matthew D. and Ganguli, Surya and Sussillo, David},
  title     = {Universality and individuality in neural dynamics across large populations of recurrent networks},
  booktitle = {Advances in Neural Information Processing Systems},
  year      = {2019},
  volume    = {32},
  pages     = {15629--15641}
}

@inproceedings{kingma2015,
  author    = {Kingma, Diederik P. and Ba, Jimmy},
  title     = {Adam: a method for stochastic optimization},
  booktitle = {International Conference on Learning Representations (ICLR)},
  year      = {2015},
  note      = {arXiv:1412.6980}
}

@inproceedings{paszke2019,
  author    = {Paszke, Adam and Gross, Sam and Massa, Francisco and Lerer, Adam and Bradbury, James and Chanan, Gregory and Killeen, Trevor and Lin, Zeming and Gimelshein, Natalia and Antiga, Luca and others},
  title     = {{PyTorch}: an imperative style, high-performance deep learning library},
  booktitle = {Advances in Neural Information Processing Systems},
  year      = {2019},
  volume    = {32},
  pages     = {8024--8035}
}

@article{pedregosa2011,
  author  = {Pedregosa, Fabian and Varoquaux, Ga{\"e}l and Gramfort, Alexandre and Michel, Vincent and Thirion, Bertrand and Grisel, Olivier and Blondel, Mathieu and Prettenhofer, Peter and Weiss, Ron and Dubourg, Vincent and others},
  title   = {Scikit-learn: machine learning in {Python}},
  journal = {Journal of Machine Learning Research},
  year    = {2011},
  volume  = {12},
  pages   = {2825--2830}
}

@article{virtanen2020,
  author  = {Virtanen, Pauli and Gommers, Ralf and Oliphant, Travis E. and Haberland, Matt and Reddy, Tyler and Cournapeau, David and Burovski, Evgeni and Peterson, Pearu and Weckesser, Warren and Bright, Jonathan and others},
  title   = {{SciPy} 1.0: fundamental algorithms for scientific computing in {Python}},
  journal = {Nature Methods},
  year    = {2020},
  volume  = {17},
  number  = {3},
  pages   = {261--272},
  doi     = {10.1038/s41592-019-0686-2}
}

@article{harris2020,
  author  = {Harris, Charles R. and Millman, K. Jarrod and van der Walt, St{\'e}fan J. and Gommers, Ralf and Virtanen, Pauli and Cournapeau, David and Wieser, Eric and Taylor, Julian and Berg, Sebastian and Smith, Nathaniel J. and others},
  title   = {Array programming with {NumPy}},
  journal = {Nature},
  year    = {2020},
  volume  = {585},
  number  = {7825},
  pages   = {357--362},
  doi     = {10.1038/s41586-020-2649-2}
}

@article{holm1979,
  author  = {Holm, Sture},
  title   = {A simple sequentially rejective multiple test procedure},
  journal = {Scandinavian Journal of Statistics},
  year    = {1979},
  volume  = {6},
  number  = {2},
  pages   = {65--70}
}

@article{besag1975,
  author  = {Besag, Julian},
  title   = {Statistical analysis of non-lattice data},
  journal = {Journal of the Royal Statistical Society. Series D (The Statistician)},
  year    = {1975},
  volume  = {24},
  number  = {3},
  pages   = {179--195},
  doi     = {10.2307/2987782}
}

@article{roudi2011,
  author  = {Roudi, Yasser and Hertz, John},
  title   = {Mean field theory for nonequilibrium network reconstruction},
  journal = {Physical Review Letters},
  year    = {2011},
  volume  = {106},
  number  = {4},
  pages   = {048702},
  doi     = {10.1103/PhysRevLett.106.048702}
}

@article{king2014,
  author  = {King, Jean-R{\'e}mi and Dehaene, Stanislas},
  title   = {Characterizing the dynamics of mental representations: the temporal generalization method},
  journal = {Trends in Cognitive Sciences},
  year    = {2014},
  volume  = {18},
  number  = {4},
  pages   = {203--210},
  doi     = {10.1016/j.tics.2014.01.002}
}

@article{compte2000,
  author  = {Compte, Albert and Brunel, Nicolas and Goldman-Rakic, Patricia S. and Wang, Xiao-Jing},
  title   = {Synaptic mechanisms and network dynamics underlying spatial working memory in a cortical network model},
  journal = {Cerebral Cortex},
  year    = {2000},
  volume  = {10},
  number  = {9},
  pages   = {910--923},
  doi     = {10.1093/cercor/10.9.910}
}

@article{wang2001,
  author  = {Wang, Xiao-Jing},
  title   = {Synaptic reverberation underlying mnemonic persistent activity},
  journal = {Trends in Neurosciences},
  year    = {2001},
  volume  = {24},
  number  = {8},
  pages   = {455--463},
  doi     = {10.1016/S0166-2236(00)01868-3}
}

@article{ghazizadeh2021,
  author  = {Ghazizadeh, Elham and Ching, ShiNung},
  title   = {Slow manifolds within network dynamics encode working memory efficiently and robustly},
  journal = {PLOS Computational Biology},
  year    = {2021},
  volume  = {17},
  number  = {9},
  pages   = {e1009366},
  doi     = {10.1371/journal.pcbi.1009366}
}

@techreport{jaeger2001,
  author      = {Jaeger, Herbert},
  title       = {The ``echo state'' approach to analysing and training recurrent neural networks},
  institution = {German National Research Center for Information Technology},
  type        = {GMD Report},
  number      = {148},
  year        = {2001}
}

@article{maass2002,
  author  = {Maass, Wolfgang and Natschl{\"a}ger, Thomas and Markram, Henry},
  title   = {Real-time computing without stable states: a new framework for neural computation based on perturbations},
  journal = {Neural Computation},
  year    = {2002},
  volume  = {14},
  number  = {11},
  pages   = {2531--2560},
  doi     = {10.1162/089976602760407955}
}

@article{morenobote2014,
  author  = {Moreno-Bote, Rub{\'e}n and Beck, Jeffrey and Kanitscheider, Ingmar and Pitkow, Xaq and Latham, Peter and Pouget, Alexandre},
  title   = {Information-limiting correlations},
  journal = {Nature Neuroscience},
  year    = {2014},
  volume  = {17},
  number  = {10},
  pages   = {1410--1417},
  doi     = {10.1038/nn.3807}
}

@article{dasfiete2020,
  author  = {Das, Abhranil and Fiete, Ila R.},
  title   = {Systematic errors in connectivity inferred from activity in strongly recurrent networks},
  journal = {Nature Neuroscience},
  year    = {2020},
  volume  = {23},
  number  = {10},
  pages   = {1286--1296},
  doi     = {10.1038/s41593-020-0699-2}
}

@article{galgali2023,
  author  = {Galgali, Aniruddh R. and Sahani, Maneesh and Mante, Valerio},
  title   = {Residual dynamics resolves recurrent contributions to neural computation},
  journal = {Nature Neuroscience},
  year    = {2023},
  volume  = {26},
  number  = {2},
  pages   = {326--338},
  doi     = {10.1038/s41593-022-01230-2}
}

@article{langdon2025,
  author  = {Langdon, Christopher and Engel, Tatiana A.},
  title   = {Latent circuit inference from heterogeneous neural responses during cognitive tasks},
  journal = {Nature Neuroscience},
  year    = {2025},
  volume  = {28},
  number  = {3},
  pages   = {665--675},
  doi     = {10.1038/s41593-025-01869-7}
}

@article{jonas2017,
  author  = {Jonas, Eric and Kording, Konrad Paul},
  title   = {Could a neuroscientist understand a microprocessor?},
  journal = {PLOS Computational Biology},
  year    = {2017},
  volume  = {13},
  number  = {1},
  pages   = {e1005268},
  doi     = {10.1371/journal.pcbi.1005268}
}

@article{lindsay2023,
  author  = {Lindsay, Grace W. and Bau, David},
  title   = {Testing methods of neural systems understanding},
  journal = {Cognitive Systems Research},
  year    = {2023},
  volume  = {82},
  pages   = {101156},
  doi     = {10.1016/j.cogsys.2023.101156}
}

@article{driscoll2024,
  author  = {Driscoll, Laura N. and Shenoy, Krishna and Sussillo, David},
  title   = {Flexible multitask computation in recurrent networks utilizes shared dynamical motifs},
  journal = {Nature Neuroscience},
  year    = {2024},
  volume  = {27},
  number  = {7},
  pages   = {1349--1363},
  doi     = {10.1038/s41593-024-01668-6}
}

@inproceedings{turner2021,
  author    = {Turner, Elia and Dabholkar, Kabir V. and Barak, Omri},
  title     = {Charting and navigating the space of solutions for recurrent neural networks},
  booktitle = {Advances in Neural Information Processing Systems},
  year      = {2021},
  volume    = {34},
  pages     = {25320--25333}
}

@article{pagan2025,
  author  = {Pagan, Marino and Tang, Vincent D. and Aoi, Mikio C. and Pillow, Jonathan W. and Mante, Valerio and Sussillo, David and Brody, Carlos D.},
  title   = {Individual variability of neural computations underlying flexible decisions},
  journal = {Nature},
  year    = {2025},
  volume  = {639},
  number  = {8054},
  pages   = {421--429},
  doi     = {10.1038/s41586-024-08433-6}
}

@article{kriegeskorte2008,
  author  = {Kriegeskorte, Nikolaus and Mur, Marieke and Bandettini, Peter},
  title   = {Representational similarity analysis -- connecting the branches of systems neuroscience},
  journal = {Frontiers in Systems Neuroscience},
  year    = {2008},
  volume  = {2},
  pages   = {4},
  doi     = {10.3389/neuro.06.004.2008}
}

@inproceedings{kornblith2019,
  author    = {Kornblith, Simon and Norouzi, Mohammad and Lee, Honglak and Hinton, Geoffrey},
  title     = {Similarity of neural network representations revisited},
  booktitle = {Proceedings of the 36th International Conference on Machine Learning},
  series    = {Proceedings of Machine Learning Research},
  year      = {2019},
  volume    = {97},
  pages     = {3519--3529}
}

@inproceedings{ostrow2023,
  author    = {Ostrow, Mitchell and Eisen, Adam and Kozachkov, Leo and Fiete, Ila},
  title     = {Beyond geometry: comparing the temporal structure of computation in neural circuits with dynamical similarity analysis},
  booktitle = {Advances in Neural Information Processing Systems},
  year      = {2023},
  volume    = {36},
  pages     = {33824--33837},
  doi       = {10.52202/075280-1467}
}

@inproceedings{ravichander2021,
  author    = {Ravichander, Abhilasha and Belinkov, Yonatan and Hovy, Eduard},
  title     = {Probing the probing paradigm: does probing accuracy entail task relevance?},
  booktitle = {Proceedings of the 16th Conference of the European Chapter of the Association for Computational Linguistics: Main Volume},
  year      = {2021},
  pages     = {3363--3377},
  publisher = {Association for Computational Linguistics},
  doi       = {10.18653/v1/2021.eacl-main.295}
}

@article{geiger2025,
  author  = {Geiger, Atticus and Ibeling, Duligur and Zur, Amir and Chaudhary, Maheep and Chauhan, Sonakshi and Huang, Jing and Arora, Aryaman and Wu, Zhengxuan and Goodman, Noah and Potts, Christopher and Icard, Thomas},
  title   = {Causal abstraction: a theoretical foundation for mechanistic interpretability},
  journal = {Journal of Machine Learning Research},
  year    = {2025},
  volume  = {26},
  number  = {83},
  pages   = {1--64}
}

@misc{chan2022,
  author       = {Chan, Lawrence and Garriga-Alonso, Adri{\`a} and Goldowsky-Dill, Nicholas and Greenblatt, Ryan and Nitishinskaya, Jenny and Radhakrishnan, Ansh and Shlegeris, Buck and Thomas, Nate},
  title        = {Causal scrubbing: a method for rigorously testing interpretability hypotheses},
  howpublished = {AI Alignment Forum, \url{https://www.alignmentforum.org/posts/JvZhhzycHu2Yd57RN}},
  year         = {2022}
}

@inproceedings{makelov2024,
  author    = {Makelov, Aleksandar and Lange, Georg
               and Geiger, Atticus and Nanda, Neel},
  title     = {Is This the Subspace You Are Looking for?
               An Interpretability Illusion for Subspace Activation Patching},
  booktitle = {The Twelfth International Conference on Learning Representations},
  year      = {2024},
  url       = {https://openreview.net/forum?id=Ebt7JgMHv1}
}

@article{masse2019,
  author  = {Masse, Nicolas Y. and Yang, Guangyu R. and Song, H. Francis and Wang, Xiao-Jing and Freedman, David J.},
  title   = {Circuit mechanisms for the maintenance and manipulation of information in working memory},
  journal = {Nature Neuroscience},
  year    = {2019},
  volume  = {22},
  number  = {7},
  pages   = {1159--1167},
  doi     = {10.1038/s41593-019-0414-3}
}

@article{tolmachev2025,
  author  = {Tolmachev, Pavel and Engel, Tatiana A.},
  title   = {Single-unit activations confer inductive biases for emergent circuit solutions to cognitive tasks},
  journal = {Nature Machine Intelligence},
  year    = {2025},
  volume  = {7},
  number  = {10},
  pages   = {1742--1754},
  doi     = {10.1038/s42256-025-01127-2}
}

@inproceedings{cho2014,
  author    = {Cho, Kyunghyun and van Merri{\"e}nboer, Bart and Gulcehre, Caglar and Bahdanau, Dzmitry and Bougares, Fethi and Schwenk, Holger and Bengio, Yoshua},
  title     = {Learning phrase representations using {RNN} encoder--decoder for statistical machine translation},
  booktitle = {Proceedings of the 2014 Conference on Empirical Methods in Natural Language Processing (EMNLP)},
  year      = {2014},
  pages     = {1724--1734},
  publisher = {Association for Computational Linguistics},
  doi       = {10.3115/v1/D14-1179}
}

@article{darshan2022,
  author  = {Darshan, Ran and Rivkind, Alexander},
  title   = {Learning to represent continuous variables in heterogeneous neural networks},
  journal = {Cell Reports},
  year    = {2022},
  volume  = {39},
  number  = {1},
  pages   = {110612},
  doi     = {10.1016/j.celrep.2022.110612}
}

@inproceedings{sagodi2024,
  author    = {S{\'a}godi, {\'A}bel and Mart{\'i}n-S{\'a}nchez, Guillermo and Sok{\'o}{\l}, Piotr and Park, Il Memming},
  title     = {Back to the continuous attractor},
  booktitle = {Advances in Neural Information Processing Systems},
  year      = {2024},
  volume    = {37},
  pages     = {66856--66906},
  doi       = {10.52202/079017-2136}
}

@article{kaufman2014,
  author  = {Kaufman, Matthew T. and Churchland, Mark M. and Ryu, Stephen I. and Shenoy, Krishna V.},
  title   = {Cortical activity in the null space: permitting preparation without movement},
  journal = {Nature Neuroscience},
  year    = {2014},
  volume  = {17},
  number  = {3},
  pages   = {440--448},
  doi     = {10.1038/nn.3643}
}

@inproceedings{geiger2024,
  author    = {Geiger, Atticus and Wu, Zhengxuan and Potts, Christopher and Icard, Thomas and Goodman, Noah},
  title     = {Finding alignments between interpretable causal variables and distributed neural representations},
  booktitle = {Proceedings of the Third Conference on Causal Learning and Reasoning},
  series    = {Proceedings of Machine Learning Research},
  volume    = {236},
  pages     = {160--187},
  year      = {2024}
}

@article{kaplan1958,
  author  = {Kaplan, Edward L. and Meier, Paul},
  title   = {Nonparametric estimation from incomplete observations},
  journal = {Journal of the American Statistical Association},
  year    = {1958},
  volume  = {53},
  number  = {282},
  pages   = {457--481},
  doi     = {10.1080/01621459.1958.10501452}
}
\endgroup

\clearpage
\setcounter{figure}{0}
\renewcommand{\figurename}{Extended Data Fig.}
\renewcommand{\thefigure}{\arabic{figure}}

\begin{figure}[p]
\centering
\includegraphics[width=\textwidth]{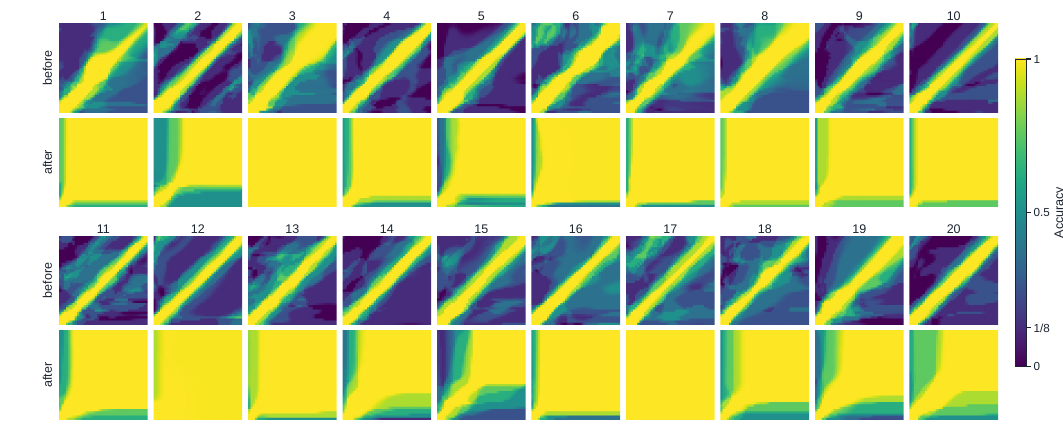}
\begin{singlespace}
\captionsetup{singlelinecheck=false}
\caption[Cross-temporal decoding in every network.]{\textbf{Cross-temporal decoding in every network.} As Fig.~\ref{fig:representation}c, for each of the 20 networks before (top) and after (bottom) training. Each cell is the accuracy on held-out trials of a decoder fitted at one moment of the 1,600-ms delay (row) and tested at another (column), both from 0 to 1,560~ms after delay onset. A bright diagonal alone indicates poor generalization across time; a matrix that is bright almost everywhere indicates that the cue can be decoded consistently throughout the delay. The colour scale is shared by all panels; titles give the network.}
\label{ed:tg}
\end{singlespace}
\end{figure}

\begin{figure}[p]
\centering
\includegraphics[width=\textwidth,height=0.77\textheight,keepaspectratio]{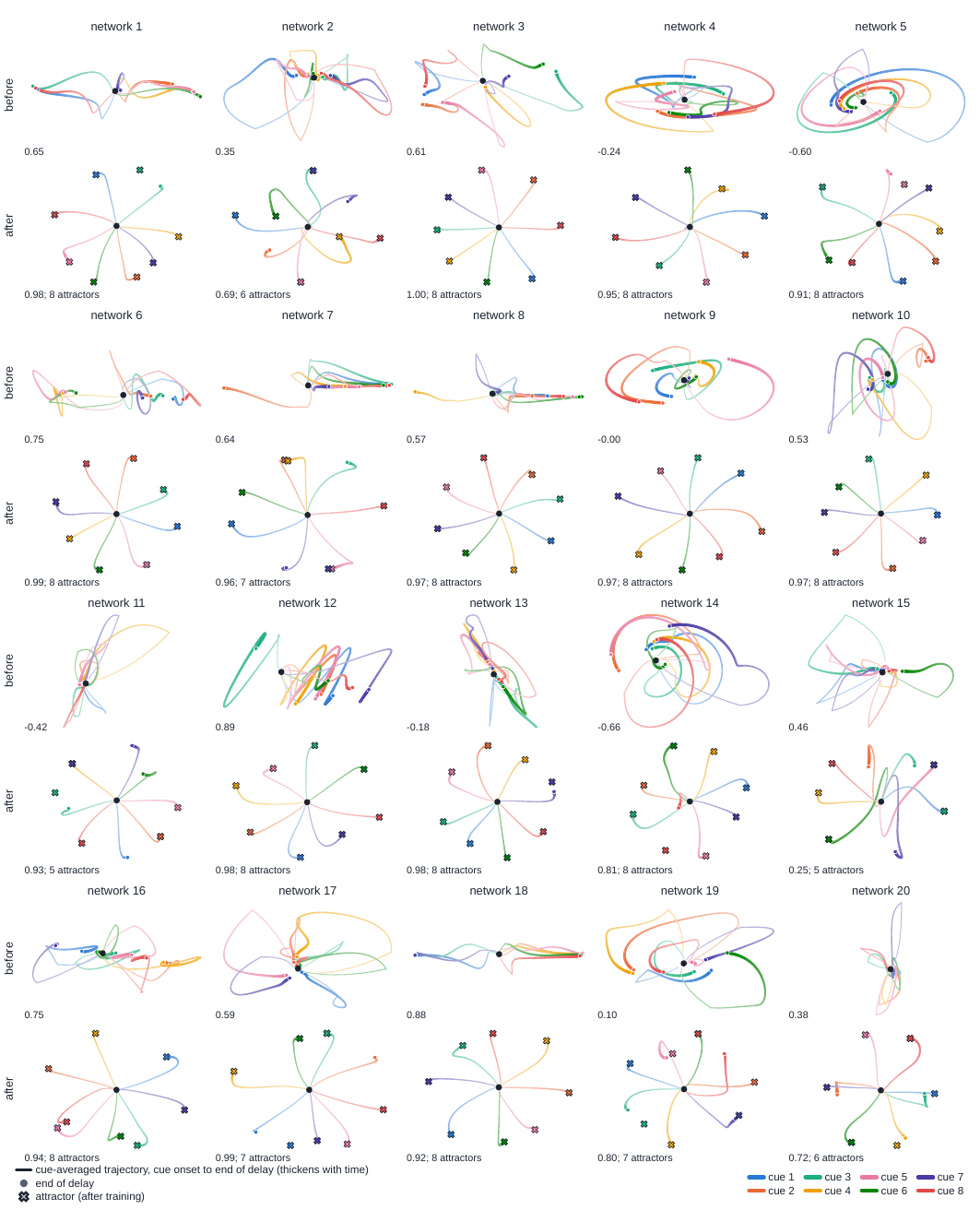}
\begin{singlespace}
\captionsetup{singlelinecheck=false}
\caption[State-space trajectories of every network before and after training.]{\textbf{State-space trajectories of every network before and after training.} As Fig.~\ref{fig:representation}e, for each of the 20 networks: cue-averaged trajectories from cue onset (black dot) to the end of the 1,600-ms delay (filled circles), projected onto the first two principal components computed for that network before (top) and after (bottom) training. Lines thicken with time and colours identify cues. Crosses mark, after training, the attractor reached when each cue's average state at the end of the delay is run without input (Methods). Numbers give the direction similarity of each network (Fig.~\ref{fig:representation}e, right; descriptive) and, after training, its number of distinct attractors. Network~8 is shown in Figs~\ref{fig:representation}e, \ref{fig:perturbation}b and \ref{fig:dynamics}c, and network~2 in Fig.~\ref{fig:dynamics}c.}
\label{ed:space}
\end{singlespace}
\end{figure}

\begin{figure}[p]
\centering
\includegraphics[width=\textwidth]{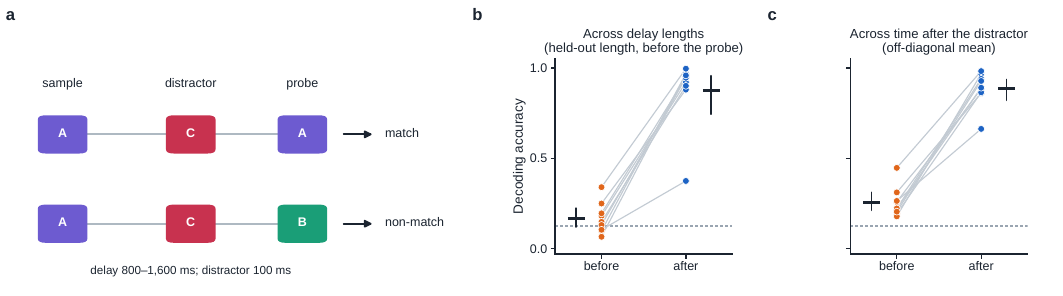}
\begin{singlespace}
\captionsetup{singlelinecheck=false}
\caption[Decoding in the distractor task.]{\textbf{Decoding in the distractor task.} \textbf{a,} Delayed match-to-sample task with a distractor: after the delay, the network reports whether a probe matches the sample, ignoring a distractor shown during the delay. \textbf{b,} Accuracy of a decoder fitted at the end of two delay lengths and tested at the end of the third (before the probe), before and after training (one-sided sign test, $P=0.002$). \textbf{c,} Mean off-diagonal accuracy of decoders fitted at one moment between the distractor and the probe and tested at others. Points are networks, grey lines join the same network, black bars are means and dashed lines mark chance (1/8). $n=9$ networks; one of ten planned networks did not learn the task and was excluded under the pre-specified rule before analysis.}
\label{ed:dms}
\end{singlespace}
\end{figure}

\begin{figure}[p]
\centering
\includegraphics[width=\textwidth]{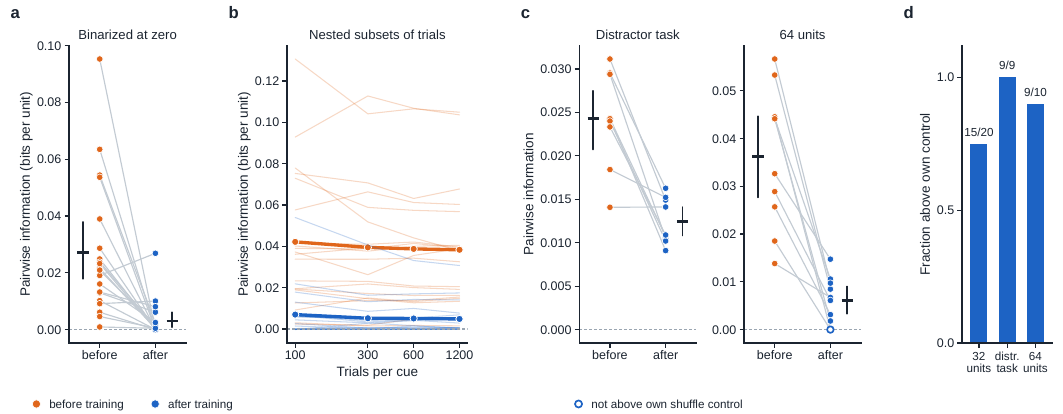}
\begin{singlespace}
\captionsetup{singlelinecheck=false}
\caption[Noise correlations under alternative measurements and in other networks.]{\textbf{Noise correlations under alternative measurements and in other networks.} \textbf{a,} As Fig.~\ref{fig:static}b, with activity binarized at zero instead of at each unit's median (lower after training in 18 of 20 networks). \textbf{b,} Pairwise information from nested subsets of 100, 300 and 600 trials per cue and from all 1,200 trials (the analysis of Fig.~\ref{fig:static}); left, before (orange) and after (blue) training, thin lines networks and thick lines means; right, change with training per network. Smaller subsets are nested within larger ones, so the four counts are not independent. \textbf{c,} As Fig.~\ref{fig:static}b, for nine networks trained on the distractor task (measured after the distractor, within each combination of sample and distractor; lower in 8 of 9, $P=0.020$) and ten networks of 64 units (lower in 10 of 10, $P=0.001$); open markers, networks not above their own shuffle control after training. \textbf{d,} Fraction of trained networks whose pairwise information exceeds their own shuffle control: 15 of 20 (32 units), 9 of 9 (distractor task) and 9 of 10 (64 units).}
\label{ed:static}
\end{singlespace}
\end{figure}

\begin{figure}[p]
\centering
\includegraphics[width=\textwidth]{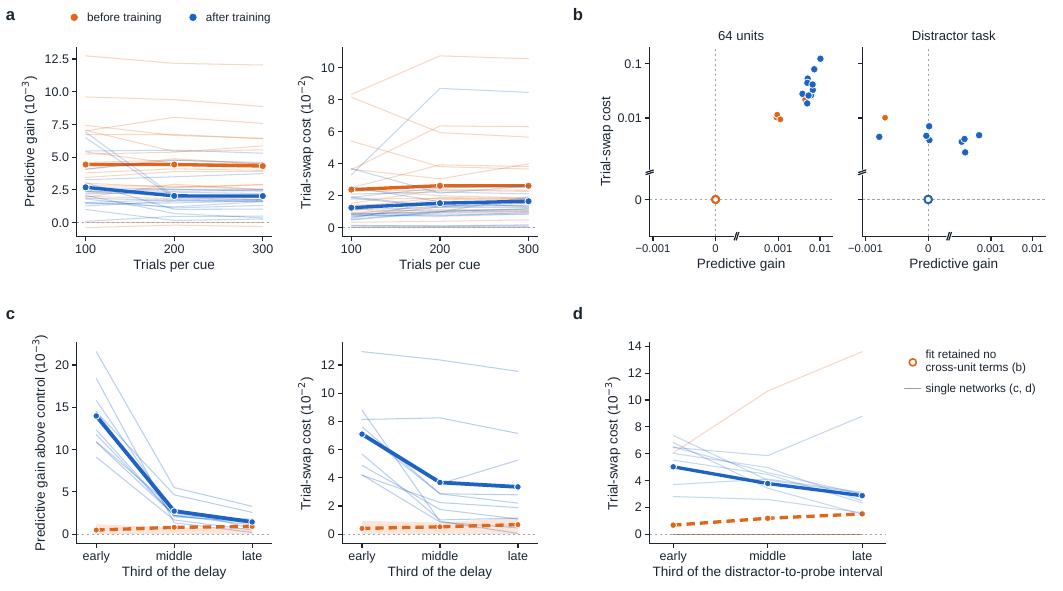}
\begin{singlespace}
\captionsetup{singlelinecheck=false}
\caption[Functional coupling with fewer trials and in other networks.]{\textbf{Functional coupling with fewer trials and in other networks.} \textbf{a,} Predictive gain (left) and trial-swap cost (right) before (orange) and after (blue) training, from nested subsets of 100 and 200 trials per cue and from all 300 trials (the analysis of Fig.~\ref{fig:temporal}), in the 20 networks of 32 units; thin lines are networks and thick lines means. The shuffle control was not repeated for the smaller subsets. \textbf{b,} As Fig.~\ref{fig:temporal}d, for ten networks of 64 units (both measures positive after training in 10 of 10; predictive gain higher after training in 10 of 10) and nine networks trained on the distractor task (measured after the distractor, with sample, distractor and time held fixed; trial-swap cost positive in the 8 networks whose fits retained cross-unit terms, predictive gain not consistently positive, $P=0.14$). Open circles mark fits that retained no cross-unit terms. \textbf{c,} As Fig.~\ref{fig:temporal}c, for the 64-unit networks. \textbf{d,} Trial-swap cost in the early, middle and late thirds of the interval between the distractor and the probe; this time course was not part of a planned test.}
\label{ed:temporal}
\end{singlespace}
\end{figure}

\begin{figure}[p]
\centering
\includegraphics[width=\textwidth]{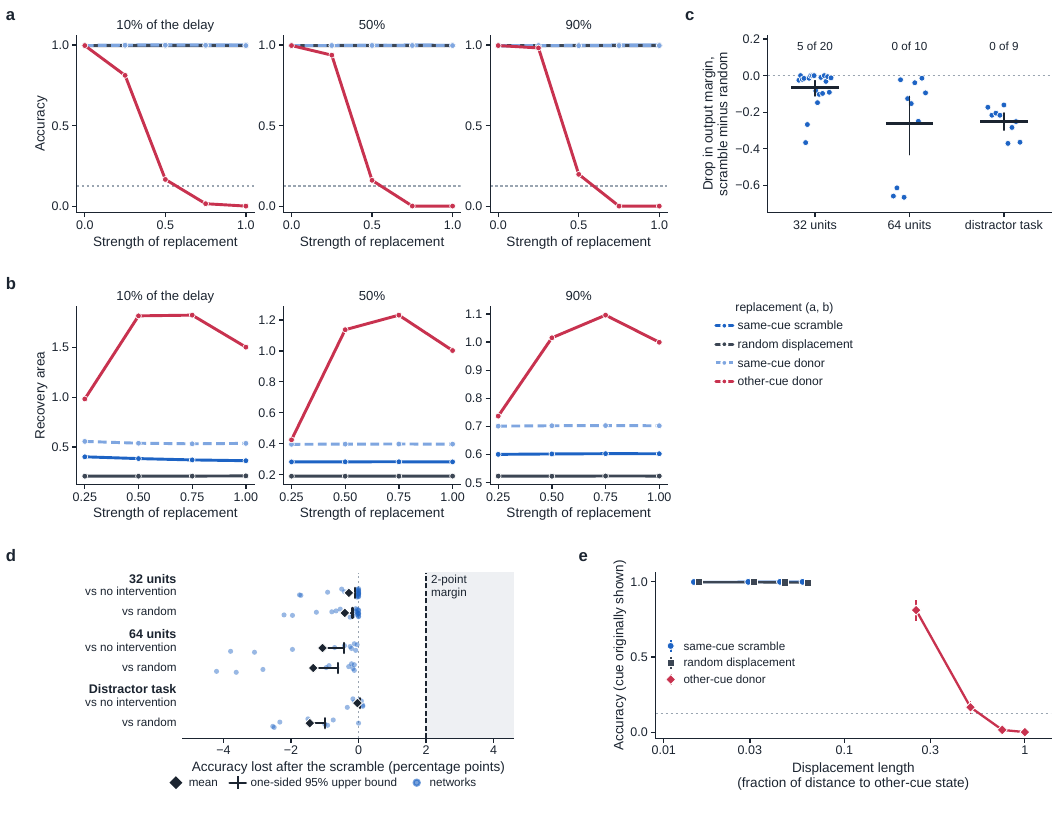}
\begin{singlespace}
\captionsetup{singlelinecheck=false}
\caption[Replacement at other times and strengths, the margins and displacement length.]{\textbf{Replacement at other times and strengths, the margins and displacement length.} \textbf{a,} Accuracy, the fraction of trials on which the network reported the original cue, after each replacement made at 10\%, 50\% or 90\% of the delay and at strengths from 0.25 to 1 (a strength $a$ moves the state a fraction $a$ of the way to the replacement); means over the 20 networks of 32 units. The dashed line marks chance. The scramble's length relative to the other-cue donor's was a median 5.5\%, 1.9\% and 0.8\% at the three times. \textbf{b,} Recovery area for the same replacements: the distance to the unperturbed trajectory, as a fraction of the initial displacement, averaged over the rest of the delay; larger values mean a slower return. After the other-cue donor, activity follows another cue's trajectory, so the distance does not return to zero. \textbf{c,} Drop in output margin (the correct output minus the strongest other output) after the same-cue scramble minus that after the random displacement, 160~ms into the delay at full strength, for every network in each cohort; black bars are means and numbers count networks with positive values. An expectation from the discovery networks, that the scramble would reduce the margin more than the random displacement, was not borne out. \textbf{d,} Accuracy lost after the same-cue scramble relative to no intervention and to the random displacement, in percentage points (negative values mean higher accuracy after scrambling), in each cohort. Diamonds, means; bars, one-sided 95\% upper bounds; points, networks; dashed line, the 2-point margin set before analysis. \textbf{e,} Accuracy against the length of the displacement, as a fraction of the distance to the other-cue donor's state, for the scramble, the random displacement and the other-cue donor at strengths 0.25, 0.5, 0.75 and 1, 160~ms into the delay (32 units). Horizontal positions are means over networks; vertical bars, 95\% bootstrap intervals of the mean accuracy; the random displacement is offset slightly for visibility. Panels \textbf{a}--\textbf{c} and \textbf{e} are descriptive; \textbf{d} is the planned test of tolerance.}
\label{ed:grid}
\end{singlespace}
\end{figure}

\begin{figure}[p]
\centering
\includegraphics[width=\textwidth,height=0.8\textheight,keepaspectratio]{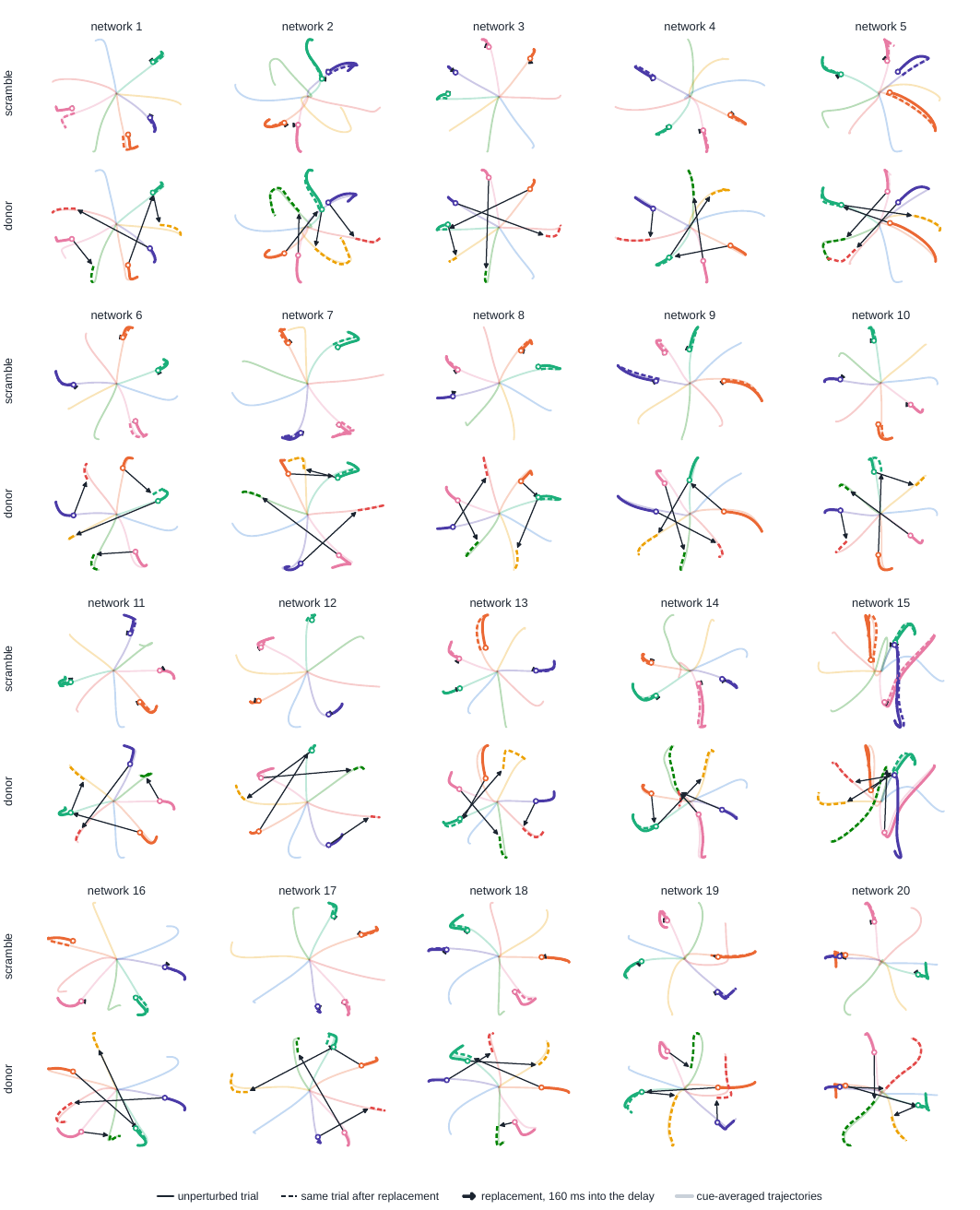}
\begin{singlespace}
\captionsetup{singlelinecheck=false}
\caption[Replacement of the population state in every network.]{\textbf{Replacement of the population state in every network.} As Fig.~\ref{fig:perturbation}b, for each of the 20 networks: one trial of each of cues 2, 3, 5 and 7, projected onto the network's first two principal components, before (solid) and after (dashed) replacement of the state 160~ms into the delay; arrows show the replacement and faint lines the cue-averaged trajectories. Top rows, same-cue scramble: the dashed line stays on the path of its own cue. Bottom rows, other-cue donor: the dashed line takes the colour of the donor cue and follows that cue's path.}
\label{ed:pert}
\end{singlespace}
\end{figure}

\begin{figure}[p]
\centering
\includegraphics[width=\textwidth]{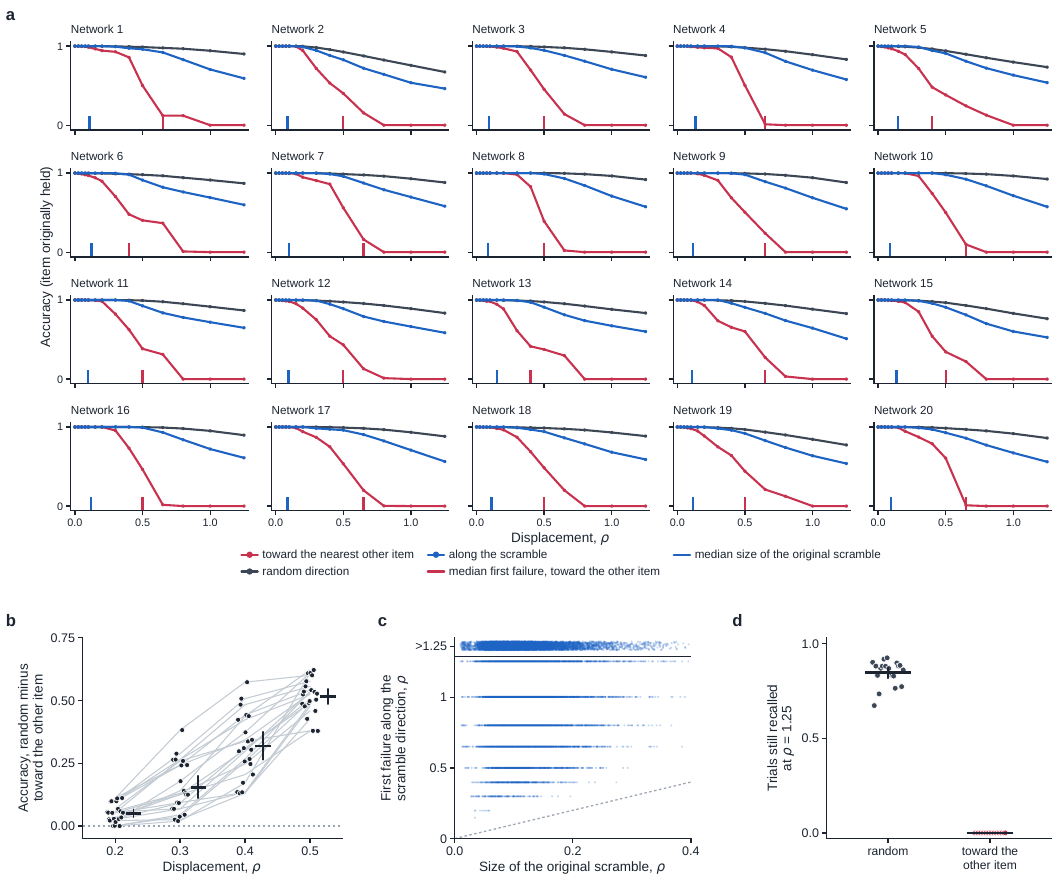}
\begin{singlespace}
\captionsetup{singlelinecheck=false}
\caption[The matched-distance boundary in every network.]{\textbf{The matched-distance boundary in every network.} \textbf{a,} Accuracy against $\rho$ for each of the 20 networks, 160~ms into the delay, toward the nearest other item (red), in random directions (dark grey; mean over eight) and along the trial's own scramble (blue). Ticks mark the network's median first failure toward the nearest other item (red) and the median size of its original scrambles (blue). \textbf{b,} Accuracy in random directions minus accuracy toward the nearest other item at $\rho=0.2$, 0.3, 0.4 and 0.5 (the planned sensitivity analysis); grey lines join the same network, black bars are means with 95\% bootstrap intervals. \textbf{c,} Every original scramble (15,948 trials pooled over networks): its size against the $\rho$ at which recall first failed along its direction; trials plotted above 1.25 did not fail within the range tested, and the dashed line is the identity. Every trial lies above it. \textbf{d,} Fraction of displacements that left recall intact at every distance up to $\rho=1.25$, per network. $n=20$ networks.}
\label{ed:boundary}
\end{singlespace}
\end{figure}

\begin{figure}[p]
\centering
\includegraphics[width=\textwidth]{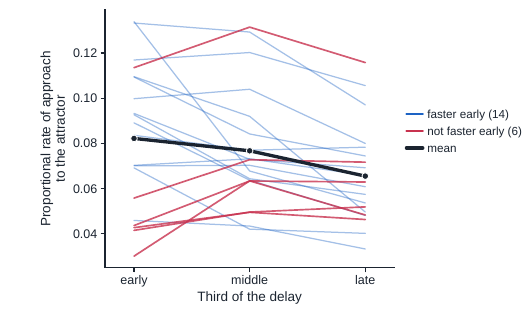}
\begin{singlespace}
\captionsetup{singlelinecheck=false}
\caption[The planned test of attractor approach and coupling timing was inconclusive.]{\textbf{The planned test of attractor approach and coupling timing was inconclusive.} Proportional rate at which each cue-averaged trajectory approaches its attractor, $\log[d(t)/d(t+1)]$, in the early, middle and late thirds of the delay, averaged over cues, for each trained network. Blue, networks with faster approach early than late (14); red, the others (6); black, mean. The planned test required faster approach early than late across networks and did not meet its criterion (one-sided sign test, $P=0.058$). $n=20$ networks.}
\label{ed:settle}
\end{singlespace}
\end{figure}

\begin{figure}[p]
\centering
\includegraphics[width=\textwidth]{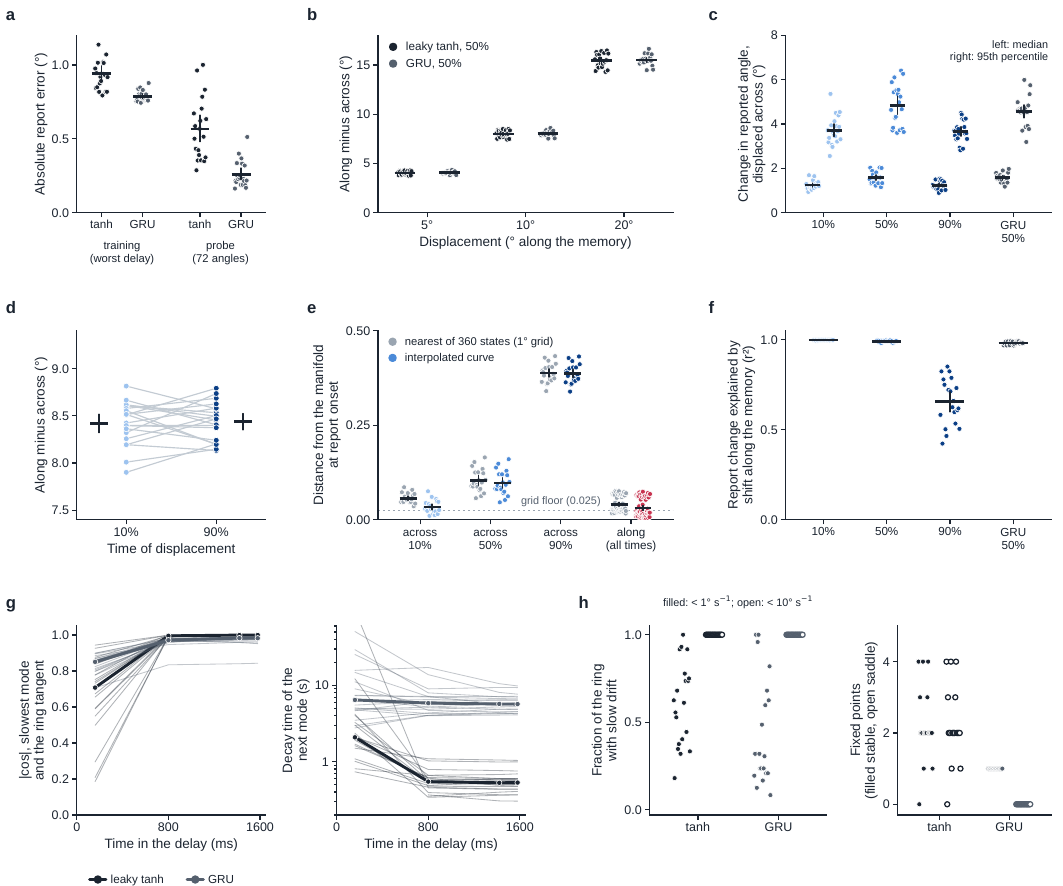}
\begin{singlespace}
\captionsetup{singlelinecheck=false}
\caption[Continuous memory in detail.]{\textbf{Continuous memory in detail.} \textbf{a,} Mean absolute error of the reported angle at the end of training on the worst of the three delays, and on the 72 angles of the causal tests (1,600-ms delay), for leaky-tanh networks and GRUs. \textbf{b,} Along-minus-across contrast at the middle of the delay for displacements of 5\textdegree, 10\textdegree{} and 20\textdegree. \textbf{c,} Change in report after displacements across the ring: median (left) and 95th percentile (right) over angles, directions and signs in each network, at 10\%, 50\% and 90\% of the delay (leaky tanh) and at 50\% (GRU). \textbf{d,} Contrast at 10\% and 90\% of the delay in each network (the timing test). \textbf{e,} Distance from the ring when the report begins, as a fraction of the applied displacement, measured to the nearest of the 360 undisplaced states (grey; the measure of an earlier version of this analysis) or to the curve interpolated between them (colour). The nearest-state measure has a discretization floor: for tangential displacements corresponding to 10\textdegree, the measured distance is 0.025 on average. \textbf{f,} Variance in the change of report after displacements across the ring explained by the shift along the ring when the report begins ($r^2$). \textbf{g,} Along the undisplaced states through the delay, the absolute cosine between the slowest mode of the linearized dynamics and the ring's tangent (left) and the decay time of the next mode (right, logarithmic axis); thin lines are networks and thick lines medians. In the leaky-tanh networks the slowest mode aligns with the ring from the middle of the delay. \textbf{h,} Fraction of the ring at the end of the delay whose slow points drift by less than 1\textdegree{} s$^{-1}$ (filled) or 10\textdegree{} s$^{-1}$ (open), and the number of stable fixed points (filled) and saddles (open) per network. Points are networks; black bars are means with 95\% bootstrap intervals. $n=20$ networks per architecture.}
\label{ed:continuous}
\end{singlespace}
\end{figure}

\end{document}